\PassOptionsToPackage{hyphens}{url}
\documentclass[10pt,a4paper,logo]{qwen}
\usepackage{times}
\usepackage[T1]{fontenc}
\usepackage{natbib}
\usepackage{algorithm,algorithmic}

\usepackage{amsmath,amsfonts,bm}

\def\eqref#1{equation~\ref{#1}}

\def\1{\bm{1}}

\DeclareMathAlphabet{\mathsfit}{\encodingdefault}{\sfdefault}{m}{sl}
\SetMathAlphabet{\mathsfit}{bold}{\encodingdefault}{\sfdefault}{bx}{n}

\usepackage{url}
\usepackage{xspace}
\usepackage{amsmath,amssymb,amsthm,mathtools}
\usepackage{booktabs}
\usepackage{multirow}
\usepackage{graphicx}
\usepackage{float}
\usepackage{placeins}
\titlespacing*{\section}{0pt}{2ex plus 2pt minus 1pt}{4pt}
\titlespacing*{\subsection}{0pt}{1.8ex plus 2pt minus 1pt}{2pt}
\titlespacing*{\subsubsection}{0pt}{1.5ex plus 1pt minus 1pt}{2pt}

\definecolor{citationblue}{RGB}{77,58,227}
\hypersetup{pdfsubject={Public preprint},pdftitle={When to Remember: Working-Set Scheduling for Agentic RL Rollouts},citecolor=citationblue,linkcolor=citationblue}

\newcommand{\method}{\mbox{\textsc{QwenKeep}}\xspace}
\newcommand{\paragraphref}[3]{\hyperlink{#2}{\S\ref*{#1}, ``#3''}}

\newcommand{\cachefirst}{C}

\title{When to Remember:
Working-Set Scheduling for Agentic RL Rollouts}

\author[1,2]{Tianqi Xu$^{*}$}
\author[1]{Yi Cao$^{*}$}
\author[1]{Lu Lv$^{*}$}
\author[1,3]{Wenjie Huang}
\author[1]{Ye Bai}
\author[1]{Xinyi Hu}
\author[1]{Jun Dai}
\author[1]{Jun Zhang\textsuperscript{\dag}}
\author[1]{Lei Chen}
\author[1]{Yue Li}
\author[1]{Mingcheng Wan}
\affil[1]{Qwen Business Unit of Alibaba}
\affil[2]{Carnegie Mellon University}
\affil[3]{Zhejiang University}

\begin{abstract}
Agentic reinforcement learning (RL) requires efficient rollout generation
across multi-turn model and tool interactions. Synchronous rollouts advance
a fixed batch of trajectories whose mean context length generally grows
as execution progresses. Early in a rollout, admitting more trajectories
can sustain efficient decode batches while others execute tools. As
contexts grow, the marginal benefit of additional decode concurrency
falls, while rebuilding evicted state becomes more expensive.
Hybrid LLMs further constrain state retention through two capacities:
context-dependent KV cache and fixed-size recurrent state per trajectory.
We introduce \method, a two-phase working-set scheduler that decides
when to favor state reuse over additional concurrency and how much work
to admit while preserving that reuse. It initially favors decode
concurrency, then switches to cache-first admission when estimated prefill savings outweigh the decode cost of reduced concurrency. KV-cache and recurrent-state budgets jointly bound the protected working set, with
reservations for subsequent context growth.
We implement \method on SGLang and evaluate it on four benchmarks with the hybrid Qwen3.5-397B and full-attention Qwen3-235B models.
On Qwen3.5-397B, \method achieves speedups of 1.76$\times$,
3.71$\times$, 2.02$\times$, and 1.08$\times$ over SGLang Model Gateway on Qwen-DeskWork-Bench, SWE-bench, Terminal-Bench, and $\tau^2$-bench, respectively.
\end{abstract}

\begin{document}
\setlength{\textfloatsep}{5pt plus 1pt minus 1pt}
\setlength{\floatsep}{5pt plus 1pt minus 1pt}
\setlength{\intextsep}{5pt plus 1pt minus 1pt}
\captionsetup{skip=4pt}
\maketitle
\suppressfloats[t]
\raggedbottom

\section{Introduction}
\label{sec:introduction}

\begin{figure}[t]
  \setlength{\parskip}{0pt}
  \centering
  \begin{minipage}[t]{0.48\linewidth}
    \vspace{0pt}
\setlength{\parskip}{0pt}
  \centering
  \includegraphics[width=\linewidth]{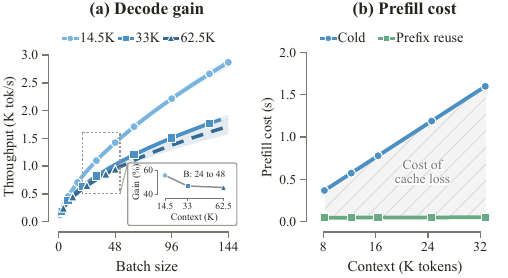}\par\nointerlineskip
  \caption{Decode gain and prefill cost (Qwen3.5-397B).}
  \label{fig:context_tradeoffs}
  \end{minipage}\hfill
  \begin{minipage}[t]{0.50\linewidth}
    \vspace{0pt}
\setlength{\parskip}{0pt}
  \centering
  \includegraphics[width=.96\linewidth]{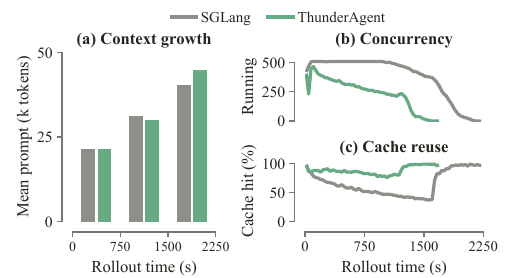}\par\nointerlineskip
  \caption{Context, concurrency, and reuse (DeskWork-Bench).}
  \label{fig:concurrency_reuse}
  \end{minipage}
\end{figure}

Agentic tasks are becoming increasingly important in real-world AI applications,
requiring multi-turn interactions with tools and environments
\citep{yao2023react,schick2023toolformer,wang2023voyager,yang2024sweagent}.
Agentic reinforcement learning (RL) develops these capabilities through
interaction and reward feedback
\citep{jin2025searchr1,qian2025toolrl,wang2025ragen}.
Unlike online serving with continuously arriving tasks, synchronous agentic RL
operates on a fixed batch of trajectories \citep{sheng2025hybridflow}.
Without new trajectories continually entering the batch, the mean context length
generally grows as execution progresses
(\S\ref{sec:resource_tradeoffs}, Figure~\ref{fig:concurrency_reuse}(a)).
As trajectories alternate between model execution and tool use, the
scheduler must decide how many trajectories to advance and whose state
to preserve across turns. These decisions change in value as contexts
grow throughout a rollout.

Early in a rollout, admitting more trajectories can sustain larger decode
batches while other trajectories execute tools. At short contexts, the
resulting batching gains can outweigh the cost of rebuilding evicted state.
As contexts grow, prefix recomputation becomes more expensive, while the
marginal benefit of additional decode concurrency decreases
(\S\ref{sec:context_compute_tradeoffs}--\ref{sec:concurrency_reuse},
Figure~\ref{fig:context_tradeoffs}). Maintaining high concurrency throughout
the rollout can therefore sacrifice increasingly valuable cross-turn reuse.

\begin{figure}[t]
  \setlength{\parskip}{0pt}
  \centering
  \includegraphics[width=\linewidth]{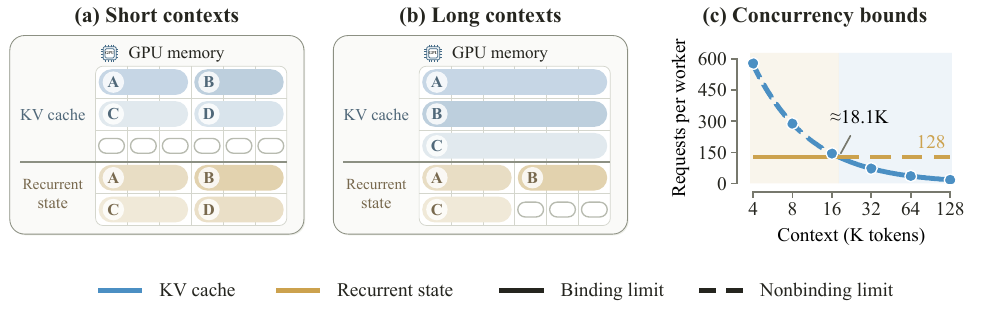}\par\nointerlineskip
  \caption{Hybrid-state occupancy and per-worker concurrency bounds using
  the Qwen3.5-397B pools in Table~\ref{tab:inference_configuration}. The KV
  bound assumes 64-token pages and no prefix sharing. With extra buffering
  and overlapped scheduling, SGLang budgets five state slots per running request,
  giving $\lfloor 640/5\rfloor=128$. Shading marks the tighter memory bound.}
  \label{fig:hybrid_capacity}
\end{figure}

Preserving cross-turn state avoids repeated prefix computation, but limits
how many trajectories can remain active. In hybrid models such as
Qwen3.5-397B~\citep{qwen2026qwen35}, this working set is constrained by two
distinct capacities: a KV cache that grows with context length and a
fixed-size recurrent state for each retained trajectory. Either pool can
limit admission even when the other has available capacity
(\S\ref{sec:hybrid_capacity}, Figure~\ref{fig:hybrid_capacity}). A scheduler
must account for both when deciding whether to admit additional work.

We introduce \method, a two-phase working-set scheduler for synchronous
agentic RL. Building on cache-aware scheduling and cross-turn state
management~\citep{li2025continuum,kang2026thunderagent,chen2026concur,xu2026war},
\method separates this problem into two decisions: when to prioritize
state reuse over additional concurrency, and how much work to admit while
preserving that reuse. It initially favors decode concurrency and then
transitions to a cache-first policy. The online transition weighs saved
prefill computation against the decode cost of reduced concurrency;
cache-first admission bounds the protected working set using both
KV-cache and recurrent-state budgets
(\S\ref{sec:qwenkeep}--\ref{sec:system}, Figure~\ref{fig:qwenkeep_overview}).

\begin{figure}[!t]
  \setlength{\parskip}{0pt}
  \centering
  \includegraphics[width=.85\textwidth]{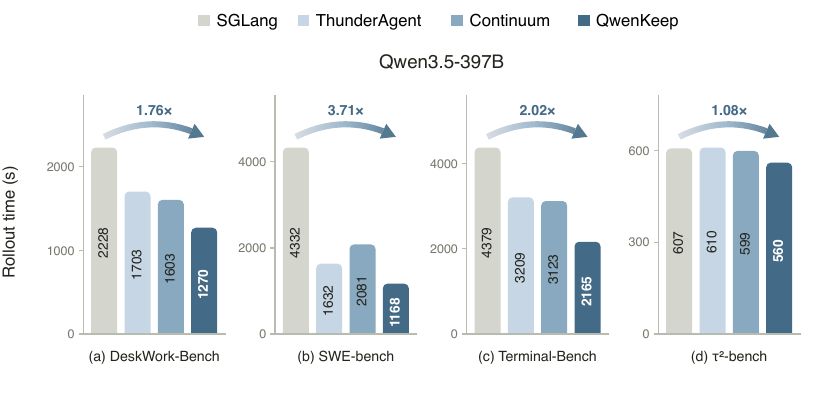}\par\nointerlineskip
  \caption{Rollout makespan on Qwen3.5-397B. Arrows compare \method with SGLang.}
  \label{fig:main_results}
\end{figure}

We evaluate \method with Qwen3.5-397B and Qwen3-235B on our internal
Qwen-DeskWork-Bench, SWE-bench~\citep{jimenez2024swebench},
Terminal-Bench~\citep{merrill2026terminalbench}, and $\tau^2$-bench~\citep{barres2025tau2bench}.
On Qwen3.5-397B, \method achieves speedups of 1.76$\times$, 3.71$\times$,
2.02$\times$, and 1.08$\times$ over SGLang Model Gateway, respectively
(Figure~\ref{fig:main_results} and Table~\ref{tab:main_results}).

\noindent Our contributions are as follows:

\noindent(1) \textit{Characterizing concurrency and state reuse.}
We characterize how context growth changes the relative benefits of
decode concurrency and cross-turn state reuse on Qwen3.5-397B, and show
how KV-cache and recurrent-state capacities jointly constrain its
trajectory working set.

\noindent(2) \textit{Online transition and joint-budget admission.}
We propose \method to decide when to favor state reuse and how much
work to admit under both memory budgets. Its online transition compares
prefill savings with the decode cost of reduced concurrency; growth
reservations account for the subsequent needs of admitted trajectories.

\noindent(3) \textit{End-to-end performance and mechanism evaluation.}
We report end-to-end rollout performance on both models and use
controlled experiments on Qwen3.5-397B to examine the contributions of
individual scheduling mechanisms.

\section{Background and Related Work}
\label{sec:background}

\paragraph{Multi-turn agentic RL rollouts.}

A rollout batch contains trajectories that alternate between LLM calls
and tool execution \citep{luo2026agentix,gao2026rollart}. Synchronous RL
waits for the required trajectories to finish, making batch makespan the
rollout objective \citep{xu2026war}. The \emph{trajectory working set}
includes admitted trajectories executing model calls or waiting for tools;
\emph{running requests} are only the subset executing in the inference~engine.

\paragraph{Prefill--decode competition.}

Prefill processes prompt tokens in parallel; decode generates tokens
incrementally. Batching amortizes model-weight reads, while longer
contexts increase KV-cache traffic. Prefix reuse avoids repeated prefill
\citep{zheng2024sglang}. Admitting more trajectories can increase decode
concurrency but also evict reusable state, making recomputation compete
with decode for GPU service \citep{chen2026concur}.

\paragraph{State footprint of hybrid LLMs.}

Full-attention KV caches grow with context length, whereas recurrent
layers retain states of fixed dimensions
\citep{gu2023mamba,yang2024gateddeltanet}. Hybrid models combine both,
including Qwen3.5, Kimi K3, GLM-5.3-Flash, and Nemotron 3 Ultra
\citep{qwen2026qwen35,kimi2026kimi3,zai2026glm53flash,nvidia2026nemotron3ultra}. Prefix reuse requires matching
KV entries and recurrent state. KV capacity bounds retained tokens;
recurrent-state capacity bounds state copies, including checkpoints and
execution buffers. Either resource can constrain the trajectory working set.

\paragraph{Related systems.}
\label{sec:related_work}

Online serving systems optimize prefix reuse, prefill--decode scheduling,
and distributed request placement
\citep{zheng2024sglang,agrawal2024sarathi,srivatsa2024preble}.
Agentic systems adapt concurrency and rollout scheduling
\citep{chen2026concur,kang2026thunderagent,xu2026war,chen2026libra}, and preserve state
across external interactions \citep{abhyankar2024infercept,gao2024cachedattention,li2025continuum}.
Building on these directions, \method treats rollout progress as a two-stage
working-set control problem, jointly accounting for decode batching versus
prefill recomputation and KV-cache versus recurrent-state capacity.
We discuss these systems and the serving primitives that support reuse
in more detail in Appendix~\ref{app:detailed_related_work}.

\section{Resource Trade-offs in Agentic RL Rollouts}
\label{sec:resource_tradeoffs}

Unlike continuous online serving, synchronous agentic RL rollouts advance
a fixed batch of trajectories toward completion. To characterize this
progression, we profile Qwen3.5-397B rollouts using SGLang Model Gateway
and ThunderAgent. Despite differences in admission policies, the mean
prompt length of in-flight client requests increases as the batch progresses
(Figure~\ref{fig:concurrency_reuse}(a)). Based on this observation, we
examine how changing inference costs create a scheduling trade-off between
trajectory concurrency and cross-turn reuse, and how two memory-capacity
constraints bound the working set in hybrid models.

\subsection{Context Growth Changes Compute Costs}
\label{sec:context_compute_tradeoffs}

Prefill and decode are the two main phases of LLM inference, but their
execution patterns create different resource bottlenecks. Prefill processes
many input tokens in parallel, reusing model weights across tokens and
achieving high arithmetic intensity; it is therefore typically compute-bound.
Decode generates one token per request per step and performs less computation
per byte fetched, so it is typically
memory-bandwidth-bound~\citep{agrawal2024sarathi}.

As contexts grow, decode incurs more KV-cache traffic per generated token.
Although batching amortizes model-weight reads across requests, KV-cache
traffic grows with batch size, reducing the marginal throughput gain from
additional concurrency~\citep{kivi}. Meanwhile, prefill must process more
input tokens, making context recomputation increasingly expensive
(Figure~\ref{fig:context_tradeoffs}).

These trends shift the balance between the throughput benefit of
larger decode batches and the cost of potential cache evictions. As contexts
grow, additional concurrency yields smaller gains, while rebuilding an
evicted context requires increasingly expensive prefill. These measurements
motivate adapting scheduling priorities as the rollout progresses rather
than using a fixed preference for concurrency or reuse.

\subsection{Concurrency Competes with Cross-Turn Reuse}
\label{sec:concurrency_reuse}

In agentic rollouts, the trade-off between decode batching and prefill
recomputation becomes a conflict between trajectory concurrency and
cross-turn state retention. Each trajectory
advances through multiple model turns interleaved with tool execution.
Admitting more trajectories increases the pool of ready work while others
execute tools, but also increases the state that must be retained across
turns. Under limited capacity, new admissions can evict the cached state
of trajectories waiting for tools, forcing repeated prefill when they resume. This cycle is commonly known
as KV-cache thrashing~\citep{kang2026thunderagent,li2025continuum,chen2026concur}.

Prior work mitigates cache thrashing by preserving KV cache across turns,
reducing repeated prefill. However, keeping cached state resident while
trajectories wait for tools leaves less capacity for admitting new
trajectories. Section~\ref{sec:context_compute_tradeoffs} shows that, at
short contexts, prefill recomputation is relatively cheap while additional
decode concurrency offers substantial throughput gains. Early in a rollout,
admission policies that prioritize cache retention can therefore be overly
conservative: they restrict how many trajectories can advance to avoid
inexpensive recomputation.

Here, we compare SGLang and ThunderAgent on the same rollout workload
(Figure~\ref{fig:concurrency_reuse}(b,c)). SGLang sustains higher concurrency,
but its cache hit rate falls markedly during the middle of the rollout.
ThunderAgent maintains a smaller running set and higher cache hit rates
over the same period. The two policies illustrate the competing benefits
of admitting more trajectories and preserving reusable state. Neither
running concurrency nor cache hit rate alone captures this balance;
the scheduling objective is the completion time of the entire rollout.

\subsection{Hybrid State Imposes Two Capacity Constraints}
\label{sec:hybrid_capacity}

Increasing concurrency requires memory for more running requests, while
preserving cross-turn reuse requires keeping state in memory when
trajectories wait for tools. In hybrid models, each trajectory requires
both attention KV cache and recurrent state. Under a fixed memory partition,
KV-cache demand grows with context length, while each recurrent state has
a fixed size
(Figure~\ref{fig:hybrid_capacity}(a,b)).

At short contexts, each request consumes relatively little KV cache, so
the KV pool can support more requests than the recurrent-state pool.
As contexts grow, the KV footprint per request increases, reducing the
concurrency that the same KV pool can support.
Figure~\ref{fig:hybrid_capacity}(c) shows the resulting transition in our
Qwen3.5-397B configuration. Recurrent-state capacity is the tighter memory
bound at short contexts, while KV-cache capacity becomes tighter at longer
contexts. Both bounds apply throughout execution;
context growth changes which constraint is more restrictive. Admission and
cross-turn retention must therefore account for both resources as the
rollout progresses.

\looseness=-1
Addressing this scheduling problem requires adapting trajectory concurrency
and cross-turn state retention to changing compute costs, while accounting
for both KV-cache and recurrent-state capacity. Here, we present \method,
a two-phase working-set scheduler for agentic RL rollouts~(Figure~\ref{fig:qwenkeep_overview}).
It prioritizes concurrency early, then protects reusable state as contexts
grow. Joint KV-cache and recurrent-state budgets bound the protected
working set to reduce expensive recomputation.

\section{\method}
\label{sec:qwenkeep}

\subsection{Design Overview}
\label{sec:qwenkeep_design_overview}

\begin{figure}[t]
  \setlength{\parskip}{0pt}
  \centering
  \includegraphics[width=\textwidth]{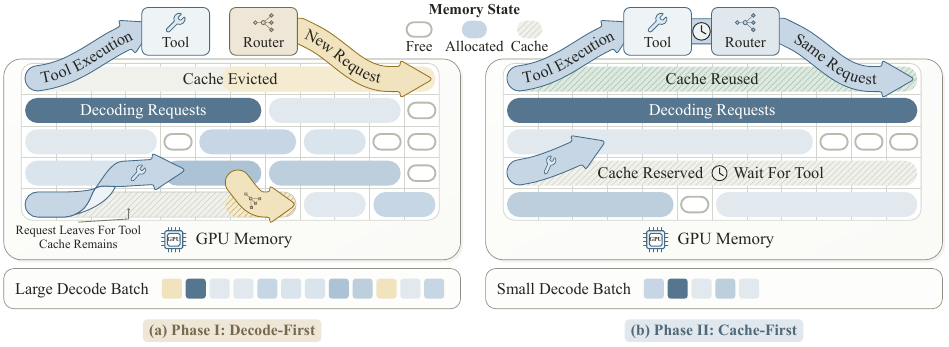}\par\nointerlineskip
  \caption{The decode-first and cache-first phases of \method.}
  \label{fig:qwenkeep_overview}
\end{figure}

\looseness=-1
\method makes two connected decisions: when state reuse is worth reducing
concurrency, and which trajectories fit in the resulting protected working
set. It schedules trajectories across model and tool turns, beginning with
a \emph{decode-first} phase that allows more trajectories to advance,
supplying ready requests while others execute tools. As contexts grow and
state reuse becomes more valuable, it switches once to a \emph{cache-first}
phase that restricts admission to preserve reusable state~(Figure~\ref{fig:qwenkeep_overview}).

The cache-first phase controls a \emph{cross-turn working set} of admitted
trajectories. A trajectory remains in this set while executing tools, so
its return is accounted for before new work is admitted. The online
transition uses the feasible cache-first working set to estimate the
concurrency cost of protecting state. Two constraints
bound the set: a KV-token budget that includes anticipated context growth,
and a recurrent-state budget for hybrid backends. This allows \method to
protect cross-turn reuse while leaving
room for admitted trajectories to continue progressing.

\subsection{Decode-First Phase}
\label{sec:decode_first}

At short contexts, additional decode concurrency offers substantial
throughput gains while prefill recomputation is relatively inexpensive
(Section~\ref{sec:context_compute_tradeoffs}).
The decode-first phase allows trajectories to enter without
a fixed working-set cap, replenishing the engines with ready requests from
other trajectories. It accepts potential cache replacement in exchange for
greater decode concurrency and earlier trajectory progress.

Within the ready pool, \emph{longest-prefix-match} (LPM) ordering prioritizes
requests with more reusable prefix tokens on their assigned worker,
combining high concurrency with available cache reuse
(\paragraphref{sec:decode_first_impl}{par:longest_prefix_match}{Longest-prefix-match scheduling}).
\method also uses \emph{thin waiting} to sustain high decode concurrency by
promptly replenishing running batches, while keeping the backend backlog
small for a fast transition to cache-first
(\paragraphref{sec:decode_first_impl}{par:thin_waiting}{Thin waiting}).

\subsection{Online Phase Transition}
\label{sec:phase_transition}

\method determines when to switch by comparing the GPU service cost of the
two phases for the same recent workload. During decode-first execution, it
measures prefill and decode time from backend counters. For the same
observed token workload, it estimates the corresponding cache-first cost
using a router-provided candidate working set that satisfies the KV-cache and
recurrent-state budgets in Eq.~\ref{eq:qwenkeep_capacity_budget}. These budgets
determine the concurrency available to cache-first, connecting the phase
decision to both KV-cache and recurrent-state capacity
(\paragraphref{sec:phase_transition_impl}{par:cost_estimation}{Cost estimation}).

Let $T_{\mathrm{pf}}^{D}$ and $T_{\mathrm{dec}}^{D}$ denote measured
prefill and decode service time summed across workers in an observation
window, and let $\widehat T_{\mathrm{pf}}^{C}$ and
$\widehat T_{\mathrm{dec}}^{C}$ denote the corresponding cache-first
estimates.

\begin{samepage}
\noindent\method switches at the first valid window in which
\begin{equation}
  T_{\mathrm{pf}}^{D}-\widehat T_{\mathrm{pf}}^{C}
    > \widehat T_{\mathrm{dec}}^{C}-T_{\mathrm{dec}}^{D}.
  \label{eq:qwenkeep_online_transition}
\end{equation}
\end{samepage}
The left-hand side is the estimated prefill saving from state reuse; the
right-hand side is the additional decode cost under the projected
concurrency. The transition is one-way. State handoff is detailed in
Section~\ref{sec:phase_transition_impl},
\hyperlink{par:per_worker_handoff}{``Per-worker handoff''}.

\subsection{Cache-First Phase}
\label{sec:cache_first}

As contexts grow, cache replacement requires increasingly expensive prefill
recomputation, while additional decode concurrency offers smaller marginal
gains. The cache-first phase therefore limits new admissions to preserve
state for a working set $\mathcal W_j$ on each worker $j$.
Here, we follow ThunderAgent's trajectory lifecycle
abstraction~\citep{kang2026thunderagent} and further connect router-level
scheduling state with instance-level cache management. Cache hints
translate working-set membership and lifecycle transitions into cache
retention priorities and release actions
(\paragraphref{sec:cache_first_impl}{par:unified_router_instance_state}{Unified router and instance state}).

The working set must fit both KV-cache and recurrent-state budgets.
KV demand grows with context length, whereas each trajectory requires a
fixed recurrent-state reservation $m_j^{\mathrm{state}}$ on worker $j$.
To leave room for generated tokens and returning tool results, we include
an anticipated KV-growth reservation
$b_i^{\mathrm{future}}(t)$ for each trajectory
(\paragraphref{sec:cache_first_impl}{par:online_growth_estimation}{Online growth estimation}).
A trajectory executing a tool remains part of the protected working set:
its current state consumes capacity, and its next model turn may require
additional KV space. A proposed working set must satisfy
\begin{equation}
  \begin{gathered}
    \sum_{i\in\mathcal W_j}
      \bigl[k_{ij}(t)+b_i^{\mathrm{future}}(t)\bigr]
      \le C_j^{\mathrm{KV}},\\[2pt]
    \sum_{i\in\mathcal W_j}m_j^{\mathrm{state}}
      \le C_j^{\mathrm{state}},
  \end{gathered}
  \label{eq:qwenkeep_capacity_budget}
\end{equation}
where $k_{ij}(t)$ is trajectory $i$'s current KV-token charge on worker $j$,
with shared prefix pages charged only once across the working set.
$C_j^{\mathrm{KV}}$ and $C_j^{\mathrm{state}}$ are the KV-token and
recurrent-state memory budgets available for admission, respectively.
Let $N_j^{\mathrm{KV}}(t)$ denote the maximum trajectory count allowed by
the KV budget for the current contexts and growth reservations, and let
$N_j^{\mathrm{state}}=\lfloor C_j^{\mathrm{state}}/m_j^{\mathrm{state}}\rfloor$
denote the recurrent-state capacity in trajectories.
The working-set size is therefore bounded by the minimum of the two
resource capacities:
\begin{equation}
  |\mathcal W_j|\le\min\!\left\{
    N_j^{\mathrm{KV}}(t),\;N_j^{\mathrm{state}}
  \right\}.
  \label{eq:qwenkeep_working_set_capacity}
\end{equation}
As contexts grow, the KV bound tightens while the recurrent-state bound
remains constant. For attention-only models, the recurrent-state bound
is inactive.

The controller updates these charges as trajectories advance. New or
resuming trajectories enter only when both constraints permit. If growth
exceeds the budget, selected trajectories are paused to release capacity;
completion also releases admission charges. This keeps admission tied to
the resources needed across successive turns
(\paragraphref{sec:cache_first_impl}{par:unified_router_instance_state}{Unified router and instance state}).

\section{Design and Implementation}
\label{sec:system}

Section~\ref{sec:qwenkeep} defines the phase decision and admission constraints.
We now describe how the router supplies ready work, updates state charges,
and coordinates these decisions with backend cache management.

\subsection{Decode-First Scheduling}
\label{sec:decode_first_impl}
\label{sec:qwenkeep_controller_impl}

\hypertarget{par:longest_prefix_match}{}
\paragraph{Longest-prefix-match scheduling.}
During decode-first, \method ranks ready requests by the number of prefix
tokens cached on their assigned worker, in descending order.
Cache-residency observations provide the matched-prefix lengths; ties
follow ready-queue arrival order. Requests with unavailable residency
observations receive the same priority as zero matches.
The controller collects requests in a short coalescing window and
dispatches them in this order subject to each worker's thin-waiting limit.
A request whose assigned worker is full remains in the ready queue while
the controller considers requests for other workers. Priorities are
recomputed in subsequent dispatch rounds as requests and cache
observations change.

\hypertarget{par:thin_waiting}{}
\paragraph{Thin waiting.}
Thin waiting serves two purposes: promptly replenishing running batches
as model calls finish, and limiting the backend backlog so that the
cache-first admission policy can take effect quickly at the phase
transition. A small waiting allowance supplies replacement requests during
feedback and dispatch delays; additional ready requests stay in the
controller rather than accumulating in the backend queue.

For worker $j$, let $\widehat R_j$ be its estimated running capacity and
$s_j$ its waiting allowance. At startup, the controller seeds
$\widehat R_j$ from the number of short ready requests that fit the KV
budget, capped by the engine's execution limit, and uses an initial
dispatch ceiling of $2\widehat R_j$ to fill the engines promptly. Once the
engine reports running or waiting requests, the ceiling becomes
$\widehat R_j+s_j$. Subsequent running-occupancy observations update the
capacity estimate within the engine's reported limit. The waiting allowance
keeps enough work near the engine for replenishment while bounding the
backlog that must drain during handoff.

\subsection{Cache-First Admission}
\label{sec:cache_first_impl}
\label{sec:capacity_accounting_impl}
\label{sec:trajectory_lifecycle_impl}

\hypertarget{par:online_growth_estimation}{}
\paragraph{Online growth estimation.}
\method estimates output length and tool-result growth using empirical
means updated online. Each completed model call contributes an
output-length sample, and each returning trajectory contributes a
tool-growth sample from its newly added context. As samples arrive,
\method updates the mean over recent completed outputs,
$\widehat b_{\mathrm{dec}}$, and the mean over observed tool-result growth,
$\widehat b_{\mathrm{tool}}$. Each admission check uses the latest estimates
to compute the per-trajectory KV reservations in
Eq.~\ref{eq:qwenkeep_future_reservation}, allowing the reserved budgets to adapt
throughout the rollout. Estimator histories are specified in
Appendix~\ref{app:growth_estimation}.

Each trajectory in the working set is in one of two execution states:
model execution or tool execution. During model execution, we reserve
space for the estimated remaining output; during tool execution, we
reserve space for the tool-result growth and the next model call's output:
\begin{equation}
  b_i^{\mathrm{future}}(t)=
  \begin{cases}
    [\widehat b_{\mathrm{dec}}-n_i^{\mathrm{out}}(t)]_+,
      & \text{model execution},\\
    \widehat b_{\mathrm{tool}}+\widehat b_{\mathrm{dec}},
      & \text{tool execution},
  \end{cases}
  \label{eq:qwenkeep_future_reservation}
\end{equation}
where $n_i^{\mathrm{out}}(t)$ counts output tokens already included in the
current context and $[z]_+=\max\{z,0\}$. Model-call completion switches the
reservation to the tool-execution branch; arrival of the next model
request switches it back. With streaming feedback, newly reported output
tokens update $n_i^{\mathrm{out}}(t)$ and the current context charge,
reducing the remaining decode reservation.

\hypertarget{par:unified_router_instance_state}{}
\paragraph{Unified router and instance state.}
Router-level admission decisions do not automatically determine which
cached state an instance retains. When a trajectory completes, the router
releases its budget to admit new work. Under LRU eviction, however, the
instance may evict an older prefix belonging to a trajectory executing
tools while retaining the completed trajectory's recently accessed state.
\method bridges this gap using cache retention
hints~\citep{thomson2025kvcachereuse}. We apply the same hint logic to both
KV-cache entries and recurrent states. Working-set trajectories receive
higher retention priority, including during tool execution; pausing lowers
this priority, and completion releases their cache references. This aligns
instance-level cache management with the router's working-set decisions.

\subsection{Phase Transition}
\label{sec:phase_transition_impl}

Algorithm~\ref{alg:qwenkeep_phase_transition} connects the cost comparison to
the per-worker working-set handoff.

\begin{figure}[t]
\centering
\begin{minipage}{0.62\linewidth}
\captionsetup{hypcap=false}
\begin{algorithm}[H]
\caption{\method phase transition}
\label{alg:qwenkeep_phase_transition}
\small
\renewcommand{\algorithmiccomment}[1]{\hfill{\(\triangleright\) \textit{#1}}}
\noindent
$\mathcal I_j$: in-flight; $\mathcal W_j$: working set;
$\mathcal H_j$: hot-cache candidates.
\par\smallskip
\begin{algorithmic}[1]
\FOR{each valid window in decode-first}
  \STATE $(T_{\mathrm{pf}}^{D},T_{\mathrm{dec}}^{D},\mathcal R)
    \gets\textsc{Observe}()$
  \STATE $\mathcal W_j\gets\textsc{RouterWorkingSet}_j(\cachefirst)$,
    $\forall j$
    \COMMENT{Eq.~\ref{eq:qwenkeep_capacity_budget}}
  \STATE $\widehat T_{\mathrm{pf}}^{C}\gets T_{\mathrm{pf}}^{D}-\textsc{PrefillSaving}(\mathcal R)$
    \COMMENT{Eq.~\ref{eq:qwenkeep_cache_first_prefill}}
  \STATE $\widehat T_{\mathrm{dec}}^{C}
    \gets\textsc{DecodeTime}(\{\alpha|\mathcal W_j|\}_j)$
    \COMMENT{Eq.~\ref{eq:qwenkeep_cache_first_batch}}
  \IF{$T_{\mathrm{pf}}^{D}-\widehat T_{\mathrm{pf}}^{C}
      >\widehat T_{\mathrm{dec}}^{C}-T_{\mathrm{dec}}^{D}$}
    \FORALL{workers $j$, independently}
      \STATE \textbf{await} $\mathcal I_j$ satisfies Eq.~\ref{eq:qwenkeep_capacity_budget}
        \COMMENT{let calls finish}
      \STATE $\mathcal W_j\gets\mathcal I_j$
        \COMMENT{keep in-flight trajectories}
      \FOR{$i\in\mathcal H_j$}
        \IF{$\mathcal W_j\cup\{i\}$ satisfies Eq.~\ref{eq:qwenkeep_capacity_budget}}
          \STATE $\mathcal W_j\gets\mathcal W_j\cup\{i\}$
            \COMMENT{add hot trajectory}
        \ENDIF
      \ENDFOR
      \STATE $\textsc{Adopt}_j(\mathcal W_j)$
        \COMMENT{pause other trajectories}
    \ENDFOR
    \STATE \textbf{return} $\cachefirst$
  \ENDIF
\ENDFOR
\end{algorithmic}
\end{algorithm}
\end{minipage}
\end{figure}

\hypertarget{par:cost_estimation}{}
\paragraph{Cost estimation.}
As discussed in Section~\ref{sec:phase_transition}, \method compares the
observed decode-first cost with the estimated cache-first cost for the
same workload. This requires predicting the change in decode concurrency
and the prefill recomputation that cache-first would avoid.

\looseness=-1
The router provides a candidate cache-first working set $\mathcal W_j$
that satisfies both budgets in Eq.~\ref{eq:qwenkeep_capacity_budget}.
Since this working set includes
trajectories executing tools, we use a concurrency coefficient $\alpha$
to map its size to the effective decode batch~size.

Let $\mathcal R$ contain requests with cache measurements in the current
window. For request $i$, let $p_i$ be its prompt length, $c_i$ its observed
cached prefix length, and $h_i$ the prefix length inherited from its own
preceding turn. We expect cache-first to retain a fraction $1-\rho$ of
$h_i$, so we use
$\widehat c_i^C=\max\{c_i,\lfloor(1-\rho)h_i\rfloor\}$.
This preserves observed cross-trajectory prefix hits, including on first
calls. The resulting estimates are
\begin{align}
  \widehat B_j^{C}
    &=\alpha\left|\mathcal W_j\right|,
    \label{eq:qwenkeep_cache_first_batch}\\
  \widehat P_{\mathrm{pf}}^{C}
    &=\sum_{i\in\mathcal R}(p_i-\widehat c_i^C).
    \label{eq:qwenkeep_cache_first_prefill}
\end{align}
$\textsc{DecodeTime}$ takes each worker's measured decode time for its
current contexts and adjusts it for the expected batch size after the switch.
$\textsc{PrefillSaving}$ estimates the time saved by increasing the reused
prefix from $c_i$ to $\widehat c_i^C$ for each request in the same window.
We specify the parameter settings and calibration procedures in
Appendix~\ref{app:phase_transition_calibration}.

\hypertarget{par:per_worker_handoff}{}
\paragraph{Per-worker handoff.}
At the switch, the router updates $\mathcal W_j$ from the in-flight
trajectories $\mathcal I_j$ and local hot-cache candidates
$\mathcal H_j$, handling two cases under the KV-cache and recurrent-state
budgets.

\emph{(1) Too many in-flight trajectories.} Immediately selecting a subset
would require interrupting model calls or withdrawing requests already
queued inside the engine. \method therefore lets calls finish until the
remaining in-flight trajectories fit the working set. Thin waiting
(\paragraphref{sec:decode_first_impl}{par:thin_waiting}{Thin waiting})
limits the engine backlog, keeping this natural contraction short.

\emph{(2) Too few in-flight trajectories.} The router retains all in-flight
trajectories and fills the remaining capacity from $\mathcal H_j$ in
decreasing cached-prefix length. \textsc{Adopt} installs the selected working set
and pauses the other trajectories, which resume when capacity becomes
available.

\subsection{Multi-Replica Routing and Load Balancing}

The router maintains a page-hash index of resident KV entries and recurrent
checkpoints on each worker, updated by cache-store, removal, and clear
events. It matches consecutive KV pages from the prompt's beginning.
For hybrid models, reuse ends at the deepest matched page with a recurrent
checkpoint.

To resume a trajectory, the controller filters workers by both memory
budgets and selects the feasible worker with the smallest additional
capacity charge, breaking ties by greater remaining capacity. It prefers
the original worker when capacity permits and the cache-reuse benefit is
sufficiently large.

\section{Evaluation}
\label{sec:evaluation}

\subsection{Experimental Setup}
\label{sec:eval_setup}

\paragraph{Hardware and model.}
We run our experiments on eight high-performance GPUs using
Qwen3.5-397B-A17B-FP8~\citep{qwen2026qwen35}, a hybrid model combining
full-attention and recurrent layers. The model is served by four
SGLang workers, with tensor parallelism of two GPUs per worker.

\paragraph{Workloads.}
We evaluate \method on four benchmarks: our internal Qwen-DeskWork-Bench,
SWE-bench Verified~\citep{jimenez2024swebench,chowdhury2024swebenchverified},
Terminal-Bench 2.0~\citep{merrill2026terminalbench}, and
$\tau^2$-bench~\citep{barres2025tau2bench}.
Qwen-DeskWork-Bench covers spreadsheet manipulation, document
processing, and report generation. It has the longest average responses
and the longest gaps between model calls, so the scheduler must decide
which states to retain while trajectories wait for tools. SWE-bench has the
most turns per trajectory and pairs long prompts with short responses,
making prefill particularly important. Terminal-Bench generates about twice
as many tokens per call as SWE-bench. $\tau^2$-bench has the
shortest prompts and responses on average. Appendix~\ref{app:workload_statistics}
reports statistics for the four evaluation replays.

\paragraph{Inference configuration.}
All methods in the main evaluation use Qwen3.5-397B's native multi-token
prediction (MTP) layer with three speculative steps and a four-token
verification budget. Each worker has 640 recurrent-state
slots and a KV cache with capacity for approximately 2.37 million tokens.
Appendix~\ref{app:inference_configuration} details the inference configuration.

\paragraph{Replay protocol.}
For each workload, all schedulers replay the same per-turn inputs,
recorded output token sequences, and tool delays. Each model call executes
on the inference backend, which enforces the recorded output tokens.
Scheduling can change timing and cache reuse while the workload stays fixed
(Appendix~\ref{app:replay_protocol}).

\paragraph{Baselines.}
We compare \method with three baselines:
ThunderAgent~\citep{kang2026thunderagent},
Continuum~\citep{li2025continuum}, and
SGLang Model Gateway~\citep{zheng2024sglang}. Scheduler configurations are detailed in
Appendix~\ref{app:baseline_configurations}.

\subsection{End-to-End Rollout Performance}
\label{sec:eval_end_to_end}

\noindent\textbf{On Qwen3.5-397B, \method achieves the shortest makespan,
the lowest P90 completion time, and the highest cache hit rate among the
four systems in Table~\ref{tab:main_results} on every workload.}
\method reduces makespan by \mbox{6.4\%--30.7\%} relative to the fastest external
baseline on each workload.
Appendix~\ref{app:kv_only_evaluation} reports the corresponding comparison
on the full-attention Qwen3-235B model.

\begin{table}[!t]
  \setlength{\parskip}{0pt}
  \centering
\caption{End-to-end rollout results on Qwen3.5-397B across four benchmarks.}
\label{tab:main_results}
\vspace{4pt}
\begingroup
\small
\setlength{\tabcolsep}{2pt}
\renewcommand{\arraystretch}{1.12}
\definecolor{resultred}{RGB}{190,45,45}
\definecolor{resultgreen}{RGB}{55,128,80}
\definecolor{resultgray}{RGB}{150,150,150}
\newcommand{\resultbase}[1]{\makebox[53.5pt][l]{\makebox[27pt][r]{#1}}}
\newcommand{\resultcell}[3]{\makebox[53.5pt][l]{\makebox[27pt][r]{#1}\hspace{1.5pt}\makebox[25pt][l]{\raisebox{-0.45ex}{\textcolor{#3}{\fontsize{5.5}{6}\selectfont\bfseries(#2)}}}}}
\newcommand{\resulthead}[2]{\begingroup\setbox0=\hbox{#2}\makebox[53.5pt][l]{\makebox[27pt][r]{\makebox[\wd0][c]{#1}}}\endgroup}
\begin{minipage}[t]{.49\linewidth}
\centering
\begin{tabular}{@{}lrrr@{}}
\multicolumn{4}{c}{\textbf{(a) DeskWork-Bench}} \\
\toprule
\makebox[58pt][c]{Method} & \resulthead{Time (s) $\downarrow$}{2228.5} & \resulthead{P90 (s) $\downarrow$}{1863.5} & \resulthead{Hit (\%) $\uparrow$}{95.12} \\
\midrule
SGLang & \resultcell{2228.5}{+75.5\%}{resultred} & \resultcell{1863.5}{+79.6\%}{resultred} & \resultcell{66.34}{\textminus 28.78}{resultred} \\
ThunderAgent & \resultcell{1702.7}{+34.1\%}{resultred} & \resultcell{1342.7}{+29.4\%}{resultred} & \resultcell{87.18}{\textminus 7.95}{resultred} \\
Continuum & \resultcell{1603.1}{+26.3\%}{resultred} & \resultcell{1256.4}{+21.1\%}{resultred} & \resultcell{88.45}{\textminus 6.67}{resultred} \\
\textbf{\method} & \resultbase{\textbf{1269.6}} & \resultbase{\textbf{1037.8}} & \resultbase{\textbf{95.12}} \\
\bottomrule
\end{tabular}
\end{minipage}\hfill
\begin{minipage}[t]{.49\linewidth}
\centering
\begin{tabular}{@{}lrrr@{}}
\multicolumn{4}{c}{\textbf{(b) SWE-bench}} \\
\toprule
\makebox[58pt][c]{Method} & \resulthead{Time (s) $\downarrow$}{4331.9} & \resulthead{P90 (s) $\downarrow$}{4070.3} & \resulthead{Hit (\%) $\uparrow$}{95.21} \\
\midrule
SGLang & \resultcell{4331.9}{+270.8\%}{resultred} & \resultcell{4070.3}{+322.7\%}{resultred} & \resultcell{48.14}{\textminus 47.07}{resultred} \\
ThunderAgent & \resultcell{1632.4}{+39.7\%}{resultred} & \resultcell{1471.3}{+52.8\%}{resultred} & \resultcell{85.69}{\textminus 9.53}{resultred} \\
Continuum & \resultcell{2081.3}{+78.2\%}{resultred} & \resultcell{1799.8}{+86.9\%}{resultred} & \resultcell{80.68}{\textminus 14.53}{resultred} \\
\textbf{\method} & \resultbase{\textbf{1168.2}} & \resultbase{\textbf{963.0}} & \resultbase{\textbf{95.21}} \\
\bottomrule
\end{tabular}
\end{minipage}
\par\vspace{10pt}
\begin{minipage}[t]{.49\linewidth}
\centering
\begin{tabular}{@{}lrrr@{}}
\multicolumn{4}{c}{\textbf{(c) Terminal-Bench}} \\
\toprule
\makebox[58pt][c]{Method} & \resulthead{Time (s) $\downarrow$}{4378.8} & \resulthead{P90 (s) $\downarrow$}{2745.8} & \resulthead{Hit (\%) $\uparrow$}{92.56} \\
\midrule
SGLang & \resultcell{4378.8}{+102.2\%}{resultred} & \resultcell{2745.8}{+118.2\%}{resultred} & \resultcell{54.15}{\textminus 38.41}{resultred} \\
ThunderAgent & \resultcell{3209.0}{+48.2\%}{resultred} & \resultcell{2161.3}{+71.8\%}{resultred} & \resultcell{68.40}{\textminus 24.16}{resultred} \\
Continuum & \resultcell{3123.0}{+44.2\%}{resultred} & \resultcell{1886.5}{+49.9\%}{resultred} & \resultcell{77.93}{\textminus 14.63}{resultred} \\
\textbf{\method} & \resultbase{\textbf{2165.1}} & \resultbase{\textbf{1258.2}} & \resultbase{\textbf{92.56}} \\
\bottomrule
\end{tabular}
\end{minipage}\hfill
\begin{minipage}[t]{.49\linewidth}
\centering
\begin{tabular}{@{}lrrr@{}}
\multicolumn{4}{c}{\textbf{(d) $\tau^2$-bench}} \\
\toprule
\makebox[58pt][c]{Method} & \resulthead{Time (s) $\downarrow$}{609.5} & \resulthead{P90 (s) $\downarrow$}{485.9} & \resulthead{Hit (\%) $\uparrow$}{93.72} \\
\midrule
SGLang & \resultcell{606.6}{+8.3\%}{resultred} & \resultcell{485.9}{+14.4\%}{resultred} & \resultcell{85.47}{\textminus 8.25}{resultred} \\
ThunderAgent & \resultcell{609.5}{+8.8\%}{resultred} & \resultcell{483.6}{+13.8\%}{resultred} & \resultcell{85.88}{\textminus 7.83}{resultred} \\
Continuum & \resultcell{598.5}{+6.9\%}{resultred} & \resultcell{447.7}{+5.4\%}{resultred} & \resultcell{89.45}{\textminus 4.27}{resultred} \\
\textbf{\method} & \resultbase{\textbf{560.0}} & \resultbase{\textbf{424.8}} & \resultbase{\textbf{93.72}} \\
\bottomrule
\end{tabular}
\end{minipage}
\endgroup
\par\smallskip\parbox{\textwidth}{\footnotesize Changes are relative to QwenKeep (percentage points for hit rate).}

\end{table}

\subsection{Phase Transition}
\label{sec:eval_phase_switching}
\label{sec:eval_online_transition}

\noindent\textbf{Online switching balances high concurrency with a high cache hit rate.}
Table~\ref{tab:phase_transition} compares Cache only, Decode only, and
\method across the four workloads, using rollout
makespan, actual switch time, and token-weighted cache hit rate.
Decode only consistently has a lower cache hit rate than Cache only.
Across all four workloads, \method
reduces makespan relative to both endpoint policies while retaining
cache hit rates close to Cache only.
Figure~\ref{fig:online_switch} evaluates phase transitions on Qwen3.5-397B
using Qwen-DeskWork-Bench.

\begin{samepage}
On DeskWork-Bench, \method triggers the transition at 223.4\,s and
finishes in 1,269.6\,s. This is within 0.3\% of the 1,266.0\,s makespan at
the 240\,s fixed switch, the fastest fixed-switch point shown in
Figure~\ref{fig:online_switch}(a).\par
\end{samepage}

\method sustains more early running requests than Cache only
(Figure~\ref{fig:online_switch}(b)) and maintains a higher cache hit rate
than Decode only during the middle of the rollout
(Figure~\ref{fig:online_switch}(c)).

\begin{table}[!t]
  \setlength{\parskip}{0pt}
  \centering
\caption{Qwen3.5-397B: QwenKeep versus endpoint policies.}
\label{tab:phase_transition}
\begingroup
\small
\setlength{\tabcolsep}{2pt}
\renewcommand{\arraystretch}{1.12}
\definecolor{phasered}{RGB}{190,45,45}
\definecolor{phasegreen}{RGB}{55,128,80}
\definecolor{phasegray}{RGB}{150,150,150}
\newcommand{\phasebase}[1]{\makebox[53.5pt][l]{\makebox[27pt][r]{#1}}}
\newcommand{\phasecell}[3]{\makebox[53.5pt][l]{\makebox[27pt][r]{#1}\hspace{1.5pt}\makebox[25pt][l]{\raisebox{-0.55ex}{\textcolor{#3}{\fontsize{5.5}{6}\selectfont\bfseries(#2)}}}}}
\newcommand{\phasehead}[2]{\begingroup\setbox0=\hbox{#2}\makebox[53.5pt][l]{\makebox[27pt][r]{\makebox[\wd0][c]{#1}}}\endgroup}
\begin{minipage}[t]{.49\linewidth}
\centering
\begin{tabular}{@{}lrrr@{}}
\multicolumn{4}{c}{\textbf{(a) DeskWork-Bench}} \\
\toprule
\makebox[58pt][c]{Method} & \phasehead{Time (s) $\downarrow$}{1747.3} & \phasehead{Switch (s)}{223.4} & \phasehead{Hit (\%) $\uparrow$}{96.09} \\
\midrule
Cache only & \phasecell{1386.0}{+9.2\%}{phasered} & \phasebase{0} & \phasecell{96.09}{+0.97}{phasegreen} \\
Decode only & \phasecell{1747.3}{+37.6\%}{phasered} & \phasebase{$\infty$} & \phasecell{88.44}{\textminus 6.68}{phasered} \\
\textbf{\method} & \phasebase{\textbf{1269.6}} & \phasebase{\textbf{223.4}} & \phasebase{\textbf{95.12}} \\
\bottomrule
\end{tabular}
\end{minipage}\hfill
\begin{minipage}[t]{.49\linewidth}
\centering
\begin{tabular}{@{}lrrr@{}}
\multicolumn{4}{c}{\textbf{(b) SWE-bench}} \\
\toprule
\makebox[58pt][c]{Method} & \phasehead{Time (s) $\downarrow$}{4705.6} & \phasehead{Switch (s)}{71.5} & \phasehead{Hit (\%) $\uparrow$}{95.21} \\
\midrule
Cache only & \phasecell{1219.5}{+4.4\%}{phasered} & \phasebase{0} & \phasecell{94.81}{\textminus 0.40}{phasered} \\
Decode only & \phasecell{4705.6}{+302.8\%}{phasered} & \phasebase{$\infty$} & \phasecell{42.23}{\textminus 52.98}{phasered} \\
\textbf{\method} & \phasebase{\textbf{1168.2}} & \phasebase{\textbf{71.5}} & \phasebase{\textbf{95.21}} \\
\bottomrule
\end{tabular}
\end{minipage}
\par\vspace{10pt}
\begin{minipage}[t]{.49\linewidth}
\centering
\begin{tabular}{@{}lrrr@{}}
\multicolumn{4}{c}{\textbf{(c) Terminal-Bench}} \\
\toprule
\makebox[58pt][c]{Method} & \phasehead{Time (s) $\downarrow$}{3978.0} & \phasehead{Switch (s)}{204.4} & \phasehead{Hit (\%) $\uparrow$}{93.76} \\
\midrule
Cache only & \phasecell{2255.0}{+4.2\%}{phasered} & \phasebase{0} & \phasecell{93.76}{+1.20}{phasegreen} \\
Decode only & \phasecell{3978.0}{+83.7\%}{phasered} & \phasebase{$\infty$} & \phasecell{66.56}{\textminus 26.00}{phasered} \\
\textbf{\method} & \phasebase{\textbf{2165.1}} & \phasebase{\textbf{204.4}} & \phasebase{\textbf{92.56}} \\
\bottomrule
\end{tabular}
\end{minipage}\hfill
\begin{minipage}[t]{.49\linewidth}
\centering
\begin{tabular}{@{}lrrr@{}}
\multicolumn{4}{c}{\textbf{(d) $\tau^2$-bench}} \\
\toprule
\makebox[58pt][c]{Method} & \phasehead{Time (s) $\downarrow$}{622.6} & \phasehead{Switch (s)}{105.3} & \phasehead{Hit (\%) $\uparrow$}{94.24} \\
\midrule
Cache only & \phasecell{622.6}{+11.2\%}{phasered} & \phasebase{0} & \phasecell{94.24}{+0.52}{phasegreen} \\
Decode only & \phasecell{607.8}{+8.5\%}{phasered} & \phasebase{$\infty$} & \phasecell{88.89}{\textminus 4.83}{phasered} \\
\textbf{\method} & \phasebase{\textbf{560.0}} & \phasebase{\textbf{105.3}} & \phasebase{\textbf{93.72}} \\
\bottomrule
\end{tabular}
\end{minipage}
\endgroup

\end{table}

\begin{figure}[!t]
  \setlength{\parskip}{0pt}
  \centering
  \includegraphics[width=\textwidth]{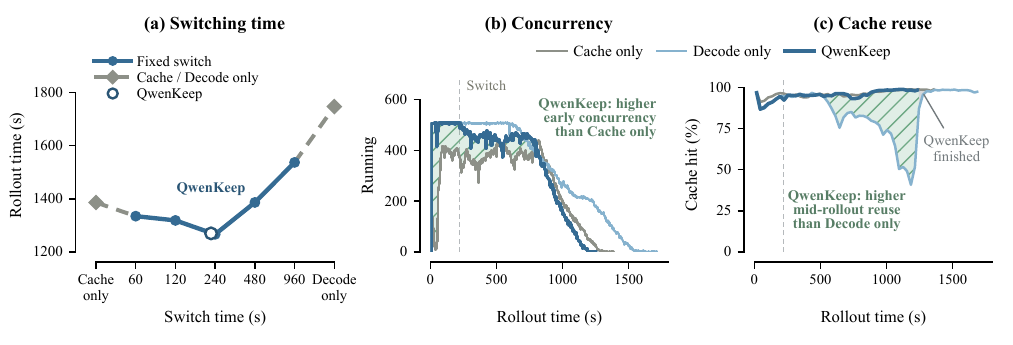}\par\nointerlineskip
  \caption{DeskWork-Bench. (a) Makespan by switch time, with an open marker for \method.
  (b) Running concurrency. (c) Token-weighted cache hit rate in 30\,s windows.
  Gray shading marks the gap between the endpoint policies after \method's last sample.}
  \label{fig:online_switch}
\end{figure}

\subsection{Working-Set Budgets and Cache Hints}
\label{sec:eval_working_set}

\noindent\textbf{Joint KV and recurrent-state accounting improves makespan and cache reuse.}
Removing either budget slows the rollout and reduces reuse, and removing
both has the largest effect (Table~\ref{tab:capacity_ablation}).
In our experiment, KV-cache capacity is relatively ample, so removing
the KV budget has a smaller effect than removing the recurrent-state budget.
With KV capacity limited to 1.8 million tokens per worker, removing the KV
budget causes a much larger increase in makespan and drop in cache hit
rate (Appendix~\ref{app:headroom}).

\begin{table}[!htb]
  \setlength{\parskip}{0pt}
  \centering
  \begin{minipage}[t]{.49\linewidth}
    \centering
\caption{Ablation for memory budgets and cache hints.}
\label{tab:capacity_ablation}
\begingroup\small
\setlength{\tabcolsep}{2pt}
\renewcommand{\arraystretch}{1.18}
\definecolor{ablred}{RGB}{190,45,45}
\definecolor{ablgreen}{RGB}{55,128,80}
\newcommand{\ablbase}[1]{\makebox[63pt][l]{\makebox[27pt][r]{#1}}}
\newcommand{\ablcell}[3]{\makebox[63pt][l]{\makebox[27pt][r]{#1}\hspace{2pt}\makebox[34pt][l]{\raisebox{-0.55ex}{\textcolor{#3}{\fontsize{6.5}{7}\selectfont\bfseries(#2)}}}}}
\newcommand{\ablhead}[2]{\begingroup\setbox0=\hbox{#2}\ablbase{\makebox[\wd0][c]{#1}}\endgroup}
\begin{tabular*}{\linewidth}{@{\extracolsep{\fill}}lrr@{}}
\toprule
\makebox[92pt][l]{Variant} & \ablhead{Time (s) $\downarrow$}{0000.0} & \ablhead{Hit (\%) $\uparrow$}{00.00} \\
\midrule
\textbf{Fixed 300\,s} (control) & \ablbase{\textbf{1275.7}} & \ablbase{\textbf{94.96}} \\
w/o KV budget & \ablcell{1350.6}{+5.9\%}{ablred} & \ablcell{94.68}{\textminus 0.28}{ablred} \\
w/o state budget & \ablcell{1444.6}{+13.2\%}{ablred} & \ablcell{90.69}{\textminus 4.27}{ablred} \\
w/o both budgets & \ablcell{2128.4}{+66.8\%}{ablred} & \ablcell{71.78}{\textminus 23.18}{ablred} \\
w/o cache hints & \ablcell{1315.3}{+3.1\%}{ablred} & \ablcell{94.68}{\textminus 0.28}{ablred} \\
\bottomrule
\end{tabular*}
\endgroup

  \end{minipage}\hfill
  \begin{minipage}[t]{.49\linewidth}
    \centering
\caption{Ablation for growth-reservation estimators.}
\label{tab:reservation_estimator}
\begingroup\small
\setlength{\tabcolsep}{2pt}
\renewcommand{\arraystretch}{1.18}
\definecolor{ablred}{RGB}{190,45,45}
\definecolor{ablgreen}{RGB}{55,128,80}
\newcommand{\ablbase}[1]{\makebox[63pt][l]{\makebox[27pt][r]{#1}}}
\newcommand{\ablcell}[3]{\makebox[63pt][l]{\makebox[27pt][r]{#1}\hspace{2pt}\makebox[34pt][l]{\raisebox{-0.55ex}{\textcolor{#3}{\fontsize{6.5}{7}\selectfont\bfseries(#2)}}}}}
\newcommand{\ablhead}[2]{\begingroup\setbox0=\hbox{#2}\ablbase{\makebox[\wd0][c]{#1}}\endgroup}
\begin{tabular*}{\linewidth}{@{\extracolsep{\fill}}lrr@{}}
\toprule
\makebox[92pt][l]{Variant} & \ablhead{Time (s) $\downarrow$}{0000.0} & \ablhead{Hit (\%) $\uparrow$}{00.00} \\
\midrule
\textbf{Mean} (control) & \ablbase{\textbf{1386.0}} & \ablbase{\textbf{96.09}} \\
P50 & \ablcell{1390.5}{+0.3\%}{ablred} & \ablcell{96.11}{+0.02}{ablgreen} \\
P75 & \ablcell{1381.8}{\textminus 0.3\%}{ablgreen} & \ablcell{96.06}{\textminus 0.03}{ablred} \\
P95 & \ablcell{1865.2}{+34.6\%}{ablred} & \ablcell{94.57}{\textminus 1.52}{ablred} \\
Max & \ablcell{2001.5}{+44.4\%}{ablred} & \ablcell{93.44}{\textminus 2.66}{ablred} \\
\bottomrule
\end{tabular*}
\endgroup

  \end{minipage}
\end{table}

\noindent\textbf{Cache hints align eviction with the admitted working set.}
Removing retention and dereference hints slows the rollout and reduces
cache reuse (Table~\ref{tab:capacity_ablation}). The hints keep the engine's
cache-retention priorities in sync with the router's working set.

\begin{figure}[!htb]
  \centering
  \includegraphics[width=\linewidth]{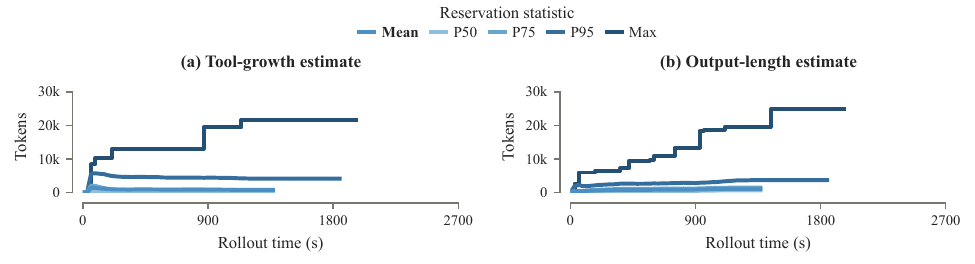}\par\nointerlineskip
  \caption{Growth-reservation estimates under Cache only.}
  \label{fig:reservation_estimates}
\end{figure}

\noindent\textbf{Mean-based reservations balance capacity and cache reuse.}
Mean, P50, and P75 yield similar makespans under Cache only
(Table~\ref{tab:reservation_estimator}). P95 and Max reserve substantially
more KV space per trajectory (Figure~\ref{fig:reservation_estimates}),
tightening the admission budget without improving cache reuse. Since
expected growth adds across trajectories in the working set, we use
the online mean as our default estimator.

\subsection{Scheduling and Implementation Choices}
\label{sec:eval_scheduling_choices}

\noindent\textbf{LPM balances early progress with reusable state.}
LPM achieves the shortest makespan among the tested fixed-switch
orderings (Table~\ref{tab:phase1_ready_order}). Compared with LPM,
short-incremental-prefill makes more early progress, and long-context-first
achieves higher cache reuse.
LPM also exhibits stronger temporal locality. Among all tested orderings,
it has the highest fraction of same-worker revisits occurring within
30\,s (Table~\ref{tab:temporal_reuse}).

\begin{table}[!htb]
  \centering
  \begin{minipage}{.76\linewidth}
    \centering
\caption{Ablation for request ordering with a 300\,s switch. Output and completions cover the first 200\,s. Running is averaged over 30--190\,s.}
\label{tab:phase1_ready_order}
\begingroup\small
\setlength{\tabcolsep}{1pt}
\renewcommand{\arraystretch}{1.18}
\definecolor{admissionred}{RGB}{190,45,45}
\definecolor{admissiongreen}{RGB}{55,128,80}
\newcommand{\admissionbase}[1]{\makebox[48pt][l]{\makebox[25pt][r]{#1}}}
\newcommand{\admissioncell}[3]{\admissionbase{#1}\llap{\makebox[21.5pt][l]{\raisebox{-0.45ex}{\textcolor{#3}{\fontsize{5.5}{6}\selectfont\bfseries(#2)}}}}}
\newcommand{\admissionhead}[2]{\begingroup\setbox0=\hbox{#2}\admissionbase{\makebox[\wd0][c]{#1}}\endgroup}
\begin{tabular*}{\columnwidth}{@{\extracolsep{\fill}}lcccrr@{}}
\toprule
\multirow{2}{*}{Policy} & \multicolumn{3}{c}{Early progress} & \multicolumn{2}{c}{Full rollout} \\
\cmidrule(lr){2-4}\cmidrule(lr){5-6}
 & Avg. running & Output (M) $\uparrow$ & Traj. $\uparrow$ & \admissionhead{Time (s) $\downarrow$}{0000.0} & \admissionhead{Hit (\%) $\uparrow$}{00.00} \\
\midrule
\textbf{LPM} (control) & 503.2 & 2.592 & 142 & \admissionbase{\textbf{1275.7}} & \admissionbase{\textbf{94.96}} \\
FIFO & 502.9 & 2.176 & 90 & \admissioncell{1496.3}{+17.3\%}{admissionred} & \admissioncell{92.49}{\textminus 2.47}{admissionred} \\
Short-first & 499.3 & 2.571 & 237 & \admissioncell{1415.8}{+11.0\%}{admissionred} & \admissioncell{93.08}{\textminus 1.88}{admissionred} \\
Short-incr. & 500.1 & 2.764 & 341 & \admissioncell{1351.0}{+5.9\%}{admissionred} & \admissioncell{94.09}{\textminus 0.87}{admissionred} \\
Long-first & 503.5 & 2.384 & 105 & \admissioncell{1329.8}{+4.2\%}{admissionred} & \admissioncell{95.19}{+0.23}{admissiongreen} \\
Long-incr. & 504.3 & 2.272 & 27 & \admissioncell{1417.4}{+11.1\%}{admissionred} & \admissioncell{93.88}{\textminus 1.08}{admissionred} \\
Random & 502.9 & 2.453 & 155 & \admissioncell{1471.9}{+15.4\%}{admissionred} & \admissioncell{93.83}{\textminus 1.13}{admissionred} \\
\bottomrule\end{tabular*}\endgroup
\par\smallskip
\parbox{\linewidth}{\footnotesize Changes are relative to LPM (percentage points for hit rate).}

  \end{minipage}
\end{table}

\noindent\textbf{Thin waiting keeps the handoff short.}
The engine runs near capacity across waiting allowances. Larger queues
leave more work to drain at the switch to cache-first admission.
The handoff takes 1.2\,s with eight waiting slots per worker, 17.1\,s with
64 slots, and 72.6\,s with an unbounded queue.
A small queue of ready requests lets the engine start prefill promptly
while keeping the transition to cache-first admission short.

\FloatBarrier
\begin{samepage}
\section{Conclusion}
\label{sec:conclusion}

We presented \method, a two-phase working-set scheduler for synchronous
agentic RL rollouts. It initially admits more trajectories to sustain
decode concurrency while others execute tools, then favors state reuse
when estimated prefill savings outweigh the decode cost of reduced
concurrency. Joint KV-cache and recurrent-state budgets bound the
protected working set, with growth reservations for subsequent turns.
On Qwen3.5-397B, \method achieves a 1.76$\times$ speedup over SGLang
Model Gateway on Qwen-DeskWork-Bench. Controlled experiments examine
each capacity constraint and scheduling choice. These measurements motivate
adapting concurrency and state retention to rollout progress under the
distinct capacity limits of hybrid models.\par
\end{samepage}

\clearpage
\setlength{\textfloatsep}{12pt plus 2pt minus 2pt}
\setlength{\floatsep}{10pt plus 2pt minus 2pt}
\setlength{\intextsep}{8pt plus 2pt minus 2pt}
\captionsetup{skip=6pt}
\raggedbottom
\begingroup
\setlength{\bibsep}{3pt plus 1pt}

\endgroup

\clearpage
\appendix
\raggedbottom
\numberwithin{table}{section}
\renewcommand{\theHtable}{appendix.\thesection.\arabic{table}}
\numberwithin{figure}{section}
\renewcommand{\theHfigure}{appendix.\thesection.\arabic{figure}}

\section{Detailed Experimental Setup}
\label{app:detailed_experimental_setup}

\subsection{Hardware and Inference Configuration}
\label{app:inference_configuration}

Table~\ref{tab:inference_configuration} lists the Qwen3.5-397B serving
configuration for the main evaluation. All methods use the same model
checkpoint and inference backend within each workload. Each worker has
640 recurrent-state slots and 2,372,480 KV token slots.

\begin{table}[H]
  \centering
  \caption{Inference configuration for Qwen3.5-397B.}
  \label{tab:inference_configuration}
  \small
  \setlength{\tabcolsep}{3pt}
  \renewcommand{\arraystretch}{1.12}
  \begin{tabular}{@{}p{0.42\linewidth}c@{}}
    \toprule
    \textbf{Setting} & \textbf{Qwen3.5-397B} \\
    \midrule
    Workers per model & 4 \\
    Tensor parallelism & 2 \\
    Weight quantization & {FP8} \\
    Engine dtype & {BF16} \\
    KV-cache precision & {FP8 E4M3} \\
    Chunked prefill size & {16,384 tokens} \\
    KV page size & {64 tokens} \\
    KV token slots per worker & 2,372,480 \\
    Recurrent-state slots per worker & 640 \\
    Native MTP speculative steps & 3 \\
    MTP verification token budget & 4 \\
    \bottomrule
  \end{tabular}
\end{table}

\subsection{Workload Statistics}
\label{app:workload_statistics}

We evaluate Qwen-DeskWork-Bench,
SWE-bench Verified~\citep{jimenez2024swebench,chowdhury2024swebenchverified},
Terminal-Bench 2.0~\citep{merrill2026terminalbench}, and
$\tau^2$-bench~\citep{barres2025tau2bench}.
Qwen-DeskWork-Bench is our main workload of document and data processing
tasks. Its trajectories combine file parsing, code execution, format
conversion, and retrieval tools to process spreadsheets and documents
and produce requested files.
SWE-bench Verified provides 500 human-validated software-repair tasks,
while Terminal-Bench 2.0 provides 89 tasks in command-line environments.
For $\tau^2$-bench, we use the Telecom domain, where conversational agents
coordinate with users and act in shared environments.

Table~\ref{tab:workload_statistics} describes the replay inputs used in
the main evaluation.
Prompt and output lengths are averaged over model calls; turn counts and
peak context lengths are averaged over trajectories. A trajectory's peak
context is the maximum prompt-plus-output length across its model calls.
Tool time is the recorded gap between consecutive model calls, including
zero-duration gaps.

\begin{table}[H]
  \centering
  \caption{Replay statistics for the four workloads in the main evaluation.}
  \label{tab:workload_statistics}
  \small
  \setlength{\tabcolsep}{3pt}
  \renewcommand{\arraystretch}{1.12}
  \newcommand{\workloadhead}[1]{\(\vcenter{\hbox{\bfseries\shortstack[c]{#1}}}\)}
  \begin{tabular}{@{}p{0.215\linewidth}cccc@{}}
    \toprule
    \noalign{\vskip .25ex}
    \workloadhead{Statistic} & \workloadhead{DeskWork-\\Bench} &
      \workloadhead{SWE-\\bench} &
      \workloadhead{Terminal-\\Bench} & \workloadhead{$\tau^2$-bench} \\
    \noalign{\vskip .5ex}
    \midrule
    Trajectories & 1,600 & 500 & 1,250 & 2,000 \\
    Model calls & 16,972 & 30,846 & 25,990 & 23,813 \\
    Turns / trajectory & 10.61 & 61.69 & 20.79 & 11.91 \\
    Prompt (K tokens) & 27.20 & 29.77 & 27.42 & 9.26 \\
    Output (tokens) & 915.90 & 237.22 & 481.76 & 132.91 \\
    Peak context (K tokens) & 32.28 & 51.95 & 28.87 & 10.45 \\
    Tool time (s) & 10.78 & 0.49 & 7.70 & 3.47 \\
    \bottomrule
  \end{tabular}
\end{table}

\begin{figure}[!t]
  \setlength{\parskip}{0pt}
  \centering
  \includegraphics[width=0.98\linewidth]{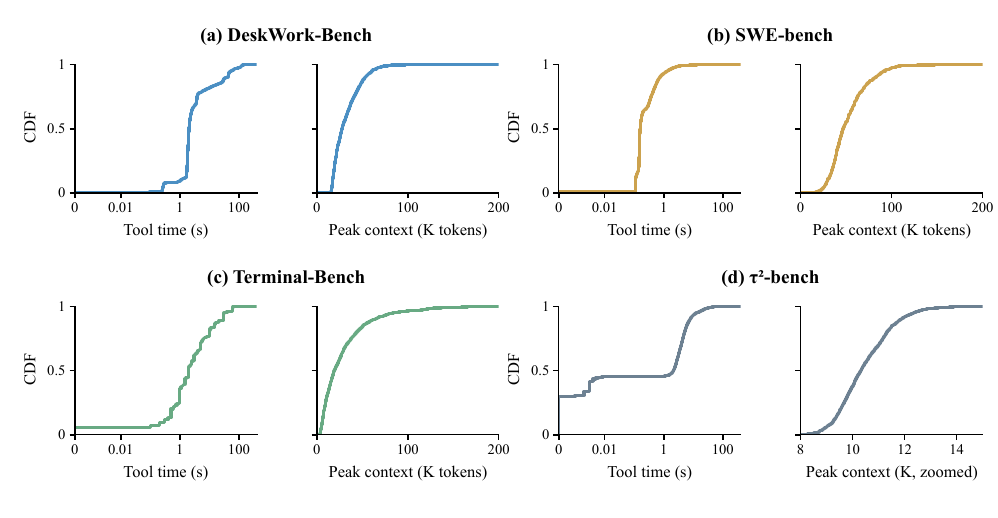}\par\nointerlineskip
  \caption{Empirical CDFs of tool time and peak trajectory context for the four replays in the main evaluation. Tool times are rounded to the nearest millisecond. The tool-time axis is logarithmic above 1\,ms. The $\tau^2$-bench peak-context panel is zoomed to 8--15K tokens.}
  \label{fig:workload_distributions}
\end{figure}

Figure~\ref{fig:workload_distributions} compares tool time and
per-trajectory peak context across the four workloads.

\subsection{Replay Protocol}
\label{app:replay_protocol}

We replay each workload as a fixed batch of multi-turn trajectories.
Each trajectory issues model calls sequentially, while independent
trajectories can progress concurrently. After a model call completes,
the driver waits for the recorded tool delay before issuing the next
call. This preserves dependencies within each trajectory while allowing
scheduling policies to change the interleaving across trajectories.

All model calls execute on the SGLang backends. The driver supplies the
recorded prompt tokens, sets each generation limit to the prescribed
output length, and disables early EOS termination. We check observed
response lengths against the replay trace. For each model--workload pair,
all methods replay matching per-turn inputs, output sequences, and tool
delays. Table~\ref{tab:inference_configuration} specifies the inference
configuration for Qwen3.5-397B. Appendix~\ref{app:kv_only_evaluation}
describes the Qwen3-235B configuration. Admission, request ordering,
replica placement, and cache management follow each method's policy.

During 397B replay, the model's native MTP layer generates draft tokens,
and the target model runs its usual verification forward pass. At token
selection, we constrain the verifier to emit the recorded token at each
output position. This keeps the committed token sequence identical to
the recorded trajectory, so each MTP step runs on the corresponding
recorded prefix across all schedulers.

\subsection{Scheduler Configurations}
\label{app:baseline_configurations}

\paragraph{SGLang Model Gateway.}
\looseness=-1
We use SGLang Model Gateway~\citep{zheng2024sglang} with cache-aware
routing. We retain the default cache-aware routing parameters of the
evaluated SGLang Model Gateway version, without workload-specific tuning.
The gateway maintains prefix-match information to balance cache locality
against worker load. When the maximum and minimum worker loads differ by
more than 64 requests and the maximum exceeds 1.5 times the minimum, it
routes to the least-loaded worker. Otherwise, it favors the worker
associated with the longest matching prefix when the prefix-match ratio
exceeds 0.3, and uses the least-loaded worker for lower matches. Routing
decisions are made for each incoming request. Request admission and
execution remain controlled by the SGLang~backend.

\paragraph{ThunderAgent.}
We evaluate ThunderAgent~\citep{kang2026thunderagent} in its program-aware
TR mode, which tracks trajectories across model execution and tool
interaction. The scheduler accounts for the token footprints of both
reasoning and acting trajectories, with an acting-token weight of 1.
For resume decisions, we enable the original acting-token decay:
\begin{equation}
  \widetilde{L}_i(t)=L_i\,2^{-t},
  \label{eq:ta_acting_decay}
\end{equation}
where $L_i$ is the trajectory's accounted token footprint and $t$ is the
number of seconds since it entered the acting state. This gives a
one-second half-life. The decay applies to the capacity estimate used for
resuming trajectories; it does not directly evict cached tokens. The
scheduler checks capacity every five seconds. Under capacity pressure,
it prioritizes pausing acting trajectories; a reasoning trajectory
selected for suspension finishes its current model call before pausing.
Resume placement processes trajectories in decreasing token-footprint
order and assigns them to workers with available capacity.

\paragraph{Continuum.}
We implement Continuum~\citep{li2025continuum} in SGLang following the
authors' open-source repository.\footnote{\url{https://github.com/Hanchenli/vllm-continuum}}
The policy combines trajectory-level FCFS ordering with temporary cache
pinning. Requests belonging to trajectories with pinned cache receive
priority; within each priority group, requests follow the trajectory's
first-arrival order. For each tool category, the predictor maintains the
arithmetic mean of all previously observed inter-turn gaps, updating it
when the next model call arrives. The evaluated implementation uses the
following cache-retention rule:
\begin{equation}
  \tau_i=
  \begin{cases}
    2\,\mathrm{s}, & \widehat{d}_i\leq 2\,\mathrm{s}
      \text{ or the category is unseen},\\
    0, & \widehat{d}_i>2\,\mathrm{s},
  \end{cases}
  \label{eq:continuum_ttl}
\end{equation}
where $\widehat{d}_i$ is the predicted inter-turn gap. Cache leases expire
during scheduler iterations, while returning requests already waiting
for admission retain their leases. Under memory pressure, the controller
releases the lease with the latest expiration time first. We retain a
100-sample window for waiting-time statistics; tool-duration means use
the full observation history.

\paragraph{\method.}
The default decode-first ordering is LPM
(\paragraphref{sec:decode_first_impl}{par:longest_prefix_match}{Longest-prefix-match scheduling}).
It ranks ready requests by cached-prefix length on their assigned worker,
breaking ties by ready-queue arrival order.
The memory-budget and cache-hint ablations in
Table~\ref{tab:capacity_ablation} use LPM ordering and a fixed switch
at 300\,s. The request-ordering ablations in
Table~\ref{tab:phase1_ready_order} vary the ordering policy while
holding the dispatch limits and the 300\,s switch time fixed.
Reservation-estimator ablations use Cache only.
The default KV planning budget leaves 5\% of the available KV-token capacity
as shared headroom beyond per-trajectory growth reservations
(Appendix~\ref{app:headroom}).

\subsection{Metrics and Measurement}
\label{app:metrics_measurement}

\paragraph{Warm-up and cache reset.}
Before timed evaluation, we issue 24 first-turn requests directly to each
of the four TP2 workers, totaling 96 warm-up requests, to exercise both
prefill and decode. All warm-up requests complete before timing begins
and are excluded from the reported metrics. After warm-up and between
replay rounds, we wait until all workers have no running or queued
requests, invoke their cache-flush interfaces, and confirm successful
completion before starting the next round. The models remain loaded
throughout this process, allowing each round to start with initialized
execution paths and cleared prefix caches. Within a replay round, cache
retention and eviction follow the evaluated scheduling policy.

\paragraph{Rollout makespan.}
We measure rollout makespan as the elapsed wall-clock time from the start
of batch replay until all trajectories complete. This includes admission
and queueing delays, model execution, and recorded tool delays, while
excluding model loading and server startup. Makespan reduction relative
to a baseline is computed as
$(T_{\mathrm{baseline}}-T_{\mathrm{QwenKeep}})/T_{\mathrm{baseline}}$.

\paragraph{P90 trajectory completion time.}
For each trajectory, we measure completion from the first driver request
of the batch to its final model response, including admission, queueing,
and tool waits. P90 is the nearest-rank 90th percentile across all
trajectories: the $\lceil 0.9N\rceil$-th sorted completion time for a batch
of $N$ trajectories.

\paragraph{Cache hit rate.}
We report token-weighted cache hit rate:
\begin{equation}
  R_{\mathrm{hit}}=\frac{\sum_q K_q}{\sum_q P_q},
  \label{eq:token_weighted_hit_rate}
\end{equation}
where $P_q$ and $K_q$ are the prompt-token count and engine-reported
cached-token count of model call $q$, respectively. We aggregate token
counts across completed replay calls rather than averaging per-request
hit rates. In Figure~\ref{fig:online_switch}(c), each complete 30\,s bin
uses the reported cached and prompt tokens of requests that start in that
bin. Empty bins are omitted. Table deltas report
relative time or count changes (\%) and absolute rate changes (pp);
red/green denote degradation/improvement. A gray (-) denotes no change
at the displayed precision.

\paragraph{Running concurrency and decode throughput.}
Running concurrency is the number of requests executing on the inference
backends, summed across the four TP2 workers. Within each reporting
window, we compute its time-weighted average from backend telemetry.
Trajectories waiting for tools or scheduler admission are excluded. For
time-series plots, decode throughput is computed from the increase in
backend decode-token counters divided by the corresponding wall-clock
interval.

\section{Profiling and Calibration Protocol}
\label{app:calibration}

\subsection{Profiling Methodology}
\label{app:context_microbenchmarks}

Figure~\ref{fig:context_tradeoffs} combines decode and prefill measurements
of Qwen3.5-397B-A17B-FP8 using TP2 SGLang workers on high-performance GPUs.

\paragraph{Decode microbenchmarks.}
We choose 14,500 tokens as the shortest profiling context because the
Qwen-DeskWork-Bench samples share a 14,275-token prefix. We also profile
33,000 and 62,500 tokens, truncating real prompts to each target length.
Each case starts with a flushed cache and generates 256 tokens per
request, with two repetitions per condition. The first generated token
is accounted for in prefill, leaving 255 decode tokens per request.
For each repetition, TP-normalized throughput is
$N_{\mathrm{dec}}/(2t_{\mathrm{dec},0})$,
where $N_{\mathrm{dec}}$ is the decode-token count and $t_{\mathrm{dec},0}$
is the TP-rank-0 decode forward time. We report the mean of the two repetitions.
Fits exclude cases split into multiple execution waves. The measured
batch ranges are 1--144, 1--128, and 1--48, respectively.

\paragraph{Prefill microbenchmarks.}
We use batch size 16 at prompt lengths of 8,192, 12,288, 16,384, 24,576,
and 32,768 tokens. Cold prefill processes the full prompt; prefix reuse
leaves 1,024 uncached tokens. Each condition has three repetitions.
Per-request GPU service time is the sum of native prefill timers across
both TP ranks divided by batch size. We report its median across repetitions.

\paragraph{Curve fitting.}
Figure~\ref{fig:context_tradeoffs} uses power-law fits for decode throughput
and separate linear fits for cold and prefix-reuse prefill costs.
Curves and markers show fitted values. Solid segments cover measured
ranges; dashed segments extrapolate. Shading shows approximate 95\%
confidence intervals for fitted means, computed from parameter covariance
and Student-$t$ critical values. The inset reports the fitted throughput
gain from batch 24 to 48. Hatching marks the fitted cost difference
between cold prefill and prefix reuse.

\paragraph{Rollout measurements.}
Figure~\ref{fig:concurrency_reuse} compares SGLang Model Gateway and
ThunderAgent using their Qwen-DeskWork-Bench runs from
Table~\ref{tab:main_results}. Time starts at the first client request of
each run. Context bars show mean prompt length in 750\,s bins, weighted by
the time between client request and response that falls within each bin.
Each run contributes only through its completion. We sum the native
running-request counts across four workers and average them over 30\,s
windows. Cache hit rate is weighted by prompt tokens for requests whose
client start falls within each 30\,s window.

\subsection{Growth-Estimator Configuration}
\label{app:growth_estimation}

\method uses the arithmetic mean for both output-length and tool-growth
estimation. The output estimator retains the most recent 4,096 completed
model-call lengths; the tool-growth estimator uses all cross-turn growth
samples observed so far. Estimates are rounded up to integer token counts
and updated only from observations available at the time of the decision.
Before samples are available, the controller uses its configured initial
budgets. Streaming output-progress updates reduce the remaining reservation
in Eq.~\ref{eq:qwenkeep_future_reservation} without adding an incomplete output
to the completed-output history.

\subsection{Phase-Transition Calibration}
\label{app:phase_transition_calibration}

\paragraph{Coefficient calibration.}
These coefficients describe the original online-controller experiment.
We estimate $\alpha$ and $\rho$ from completed cache-first reference
executions and freeze them before online evaluation. We estimate $\alpha$
from native decode batch sizes and time-averaged router active-trajectory
counts, weighted by decode passes, excluding the first 60\,s after the
phase transition. We estimate $\rho$ as the token-weighted fraction of
inherited-prefix tokens not covered by the response-reported cached
prefix, using prefixes reconstructed from replay request sequences.

\paragraph{Service-cost calibration.}
For each worker, we estimate cache-first decode time by scaling the decode
service time measured in the current window by the ratio of profiled
per-token costs at the projected and observed batch sizes.

The measured decode time reflects the current context mix. We linearly
interpolate step time from the batch-size profile and divide by batch
size for the per-token cost. For DeskWork-Bench, we approximate $h_i$ by
the preceding turn's token count capped at $p_i$, with $h_i=0$ on a first
call. We fit native prefill service time using $p_i-c$ and $p_i^2-c^2$,
where $c$ is the cached prefix length, and sum the fitted savings from
increasing it from $c_i$ to $\widehat c_i^C$ over the window.

\section{Additional Evaluation}
\label{app:temporal_reuse}

\subsection{End-to-End Rollout Performance on a Full-Attention Model}
\label{app:kv_only_evaluation}

We evaluate Qwen3-235B-A22B-Thinking-2507-FP8~\citep{qwen3technicalreport}
across the same four benchmarks. We serve the model with four SGLang
workers and tensor parallelism of two. It uses a KV-only cache and
standard autoregressive decoding. Table~\ref{tab:kv_only_inference_configuration}
lists the inference configuration.

\noindent\textbf{\method shortens makespan on DeskWork-Bench and Terminal-Bench.}
Figure~\ref{fig:kv_only_results} and Table~\ref{tab:kv_only_results} show
1.53$\times$ and 1.30$\times$ speedups over SGLang on these two workloads,
with the highest cache hit rate in both cases.
On $\tau^2$-bench, \method and Continuum achieve similar cache hit rates
(97.05\% and 97.08\%), and Continuum finishes first.

\begingroup
\setlength{\intextsep}{3pt plus 1pt minus 1pt}
\captionsetup{skip=4pt}
\begin{figure}[H]
  \setlength{\parskip}{0pt}
  \centering
  \includegraphics[width=.85\textwidth,trim=0 14bp 0 3bp,clip]{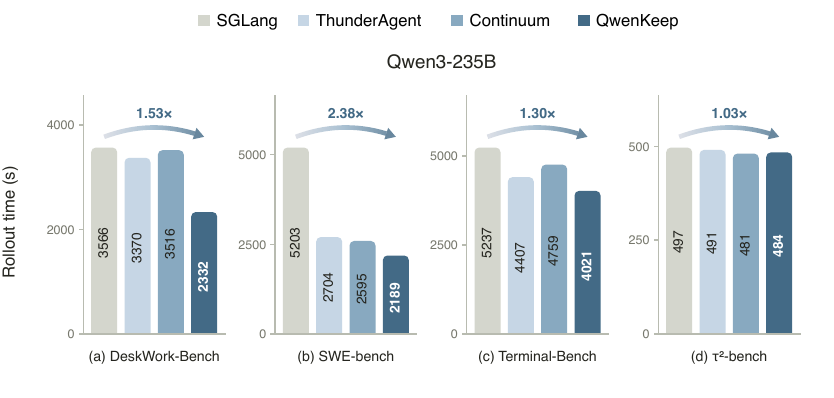}\par\nointerlineskip
  \caption{Rollout makespan on Qwen3-235B. Arrows compare \method with SGLang.}
  \label{fig:kv_only_results}
\end{figure}

\begin{table}[H]
  \setlength{\parskip}{0pt}
  \centering
\caption{End-to-end rollout results on Qwen3-235B across four benchmarks.}
\label{tab:kv_only_results}
\vspace{4pt}
\begingroup
\small
\setlength{\tabcolsep}{2pt}
\renewcommand{\arraystretch}{1.12}
\definecolor{resultred}{RGB}{190,45,45}
\definecolor{resultgreen}{RGB}{55,128,80}
\definecolor{resultgray}{RGB}{150,150,150}
\newcommand{\resultbase}[1]{\makebox[53.5pt][l]{\makebox[27pt][r]{#1}}}
\newcommand{\resultcell}[3]{\makebox[53.5pt][l]{\makebox[27pt][r]{#1}\hspace{1.5pt}\makebox[25pt][l]{\raisebox{-0.45ex}{\textcolor{#3}{\fontsize{5.5}{6}\selectfont\bfseries(#2)}}}}}
\newcommand{\resulthead}[2]{\begingroup\setbox0=\hbox{#2}\makebox[53.5pt][l]{\makebox[27pt][r]{\makebox[\wd0][c]{#1}}}\endgroup}
\begin{minipage}[t]{.49\linewidth}
\centering
\begin{tabular}{@{}lrrr@{}}
\multicolumn{4}{c}{\textbf{(a) DeskWork-Bench}} \\
\toprule
\makebox[58pt][c]{Method} & \resulthead{Time (s) $\downarrow$}{3566.0} & \resulthead{P90 (s) $\downarrow$}{3053.7} & \resulthead{Hit (\%) $\uparrow$}{94.78} \\
\midrule
SGLang & \resultcell{3566.0}{+52.9\%}{resultred} & \resultbase{2995.8} & \resultcell{74.84}{\textminus 19.94}{resultred} \\
ThunderAgent & \resultcell{3370.5}{+44.5\%}{resultred} & \resultbase{2897.5} & \resultcell{84.85}{\textminus 9.93}{resultred} \\
Continuum & \resultcell{3516.0}{+50.8\%}{resultred} & \resultbase{3053.7} & \resultcell{75.85}{\textminus 18.93}{resultred} \\
\textbf{\method} & \resultbase{\textbf{2332.3}} & \resultbase{\textbf{1976.7}} & \resultbase{\textbf{94.78}} \\
\bottomrule
\end{tabular}
\end{minipage}\hfill
\begin{minipage}[t]{.49\linewidth}
\centering
\begin{tabular}{@{}lrrr@{}}
\multicolumn{4}{c}{\textbf{(b) SWE-bench}} \\
\toprule
\makebox[58pt][c]{Method} & \resulthead{Time (s) $\downarrow$}{5202.6} & \resulthead{P90 (s) $\downarrow$}{4584.9} & \resulthead{Hit (\%) $\uparrow$}{95.47} \\
\midrule
SGLang & \resultcell{5202.6}{+137.7\%}{resultred} & \resultbase{4584.9} & \resultcell{65.78}{\textminus 29.69}{resultred} \\
ThunderAgent & \resultcell{2703.8}{+23.5\%}{resultred} & \resultbase{2306.5} & \resultcell{89.49}{\textminus 5.98}{resultred} \\
Continuum & \resultcell{2595.2}{+18.6\%}{resultred} & \resultbase{1938.5} & \resultcell{95.21}{\textminus 0.26}{resultred} \\
\textbf{\method} & \resultbase{\textbf{2188.8}} & \resultbase{\textbf{1823.3}} & \resultbase{\textbf{95.47}} \\
\bottomrule
\end{tabular}
\end{minipage}
\par\vspace{10pt}
\begin{minipage}[t]{.49\linewidth}
\centering
\begin{tabular}{@{}lrrr@{}}
\multicolumn{4}{c}{\textbf{(c) Terminal-Bench}} \\
\toprule
\makebox[58pt][c]{Method} & \resulthead{Time (s) $\downarrow$}{5237.4} & \resulthead{P90 (s) $\downarrow$}{2827.8} & \resulthead{Hit (\%) $\uparrow$}{95.15} \\
\midrule
SGLang & \resultcell{5237.4}{+30.3\%}{resultred} & \resultbase{2380.5} & \resultcell{87.41}{\textminus 7.74}{resultred} \\
ThunderAgent & \resultcell{4406.8}{+9.6\%}{resultred} & \resultbase{2423.8} & \resultcell{87.14}{\textminus 8.01}{resultred} \\
Continuum & \resultcell{4758.9}{+18.4\%}{resultred} & \resultbase{2827.8} & \resultcell{84.95}{\textminus 10.20}{resultred} \\
\textbf{\method} & \resultbase{\textbf{4020.6}} & \resultbase{\textbf{1896.1}} & \resultbase{\textbf{95.15}} \\
\bottomrule
\end{tabular}
\end{minipage}\hfill
\begin{minipage}[t]{.49\linewidth}
\centering
\begin{tabular}{@{}lrrr@{}}
\multicolumn{4}{c}{\textbf{(d) $\tau^2$-bench}} \\
\toprule
\makebox[58pt][c]{Method} & \resulthead{Time (s) $\downarrow$}{496.7} & \resulthead{P90 (s) $\downarrow$}{346.6} & \resulthead{Hit (\%) $\uparrow$}{97.08} \\
\midrule
SGLang & \resultcell{496.7}{+2.7\%}{resultred} & \resultbase{325.2} & \resultcell{96.88}{\textminus 0.17}{resultred} \\
ThunderAgent & \resultcell{490.7}{+1.4\%}{resultred} & \resultbase{346.6} & \resultcell{95.59}{\textminus 1.46}{resultred} \\
Continuum & \resultcell{480.7}{\textminus 0.6\%}{resultgreen} & \resultbase{326.7} & \resultcell{97.08}{+0.03}{resultgreen} \\
\textbf{\method} & \resultbase{\textbf{483.8}} & \resultbase{\textbf{327.2}} & \resultbase{\textbf{97.05}} \\
\bottomrule
\end{tabular}
\end{minipage}
\endgroup
\par\smallskip\parbox{\textwidth}{\footnotesize Changes are relative to QwenKeep (percentage points for hit rate).}

\end{table}
\endgroup

\begin{table}[H]
  \centering
  \caption{Inference configuration for Qwen3-235B.}
  \label{tab:kv_only_inference_configuration}
  \small
  \setlength{\tabcolsep}{3pt}
  \renewcommand{\arraystretch}{1.12}
  \begin{tabular}{@{}p{0.42\linewidth}c@{}}
    \toprule
    \textbf{Setting} & \textbf{Qwen3-235B} \\
    \midrule
    Workers per model & 4 \\
    Tensor parallelism & 2 \\
    Weight quantization & {FP8} \\
    Engine dtype & {BF16} \\
    KV-cache precision & {FP8 E4M3} \\
    Chunked prefill size & {16,384 tokens} \\
    KV page size & {64 tokens} \\
    KV token slots per worker & 2,873,088 \\
    Decoding & Standard autoregressive \\
    \bottomrule
  \end{tabular}
\end{table}

\subsection{Short-Term Trajectory Reuse}
\label{app:short_term_reuse}

We analyze the DeskWork-Bench ordering runs in
Table~\ref{tab:phase1_ready_order} over the first 200\,s after the router
receives its first request. A dispatch counts as a revisit if the preceding
call in the same trajectory was dispatched to the same worker. We report
the share of those revisits whose two dispatches are at most 30\,s apart.

\begin{table}[H]
\centering
\caption{Short-term same-worker revisits in the first 200\,s.}
\label{tab:temporal_reuse}
\begingroup\small
\setlength{\tabcolsep}{5pt}
\renewcommand{\arraystretch}{1.12}
\begin{tabular}{@{}lrr@{}}
\toprule
Policy & Dispatches & Share of revisits within 30\,s (\%) \\
\midrule
LPM & 4,208 & \textbf{45.36} \\
FIFO & 3,824 & 4.77 \\
Short-first & 4,482 & 31.47 \\
Short-incr. & 4,775 & 39.18 \\
Long-first & 3,983 & 37.18 \\
Long-incr. & 3,691 & 22.33 \\
Random & 4,125 & 28.67 \\
\bottomrule\end{tabular}\endgroup\end{table}

In Table~\ref{tab:temporal_reuse}, 45.36\% of LPM's same-worker revisits
occur within 30\,s, the highest share among the tested policies. The
corresponding shares are 39.18\% for short-incremental-prefill and 4.77\%
for FIFO.

\subsection{Admission Under High KV Pressure}
\label{app:headroom}

We replay the 1,600 DeskWork-Bench trajectories with four TP2 workers,
a fixed 240\,s switch, and KV capacity limited to 1.8 million tokens per
worker. The two pressure runs use the same capacity, switch time, and
5\% planning headroom. They differ in whether the KV admission budget
is enforced. Table~\ref{tab:headroom_pressure} also includes the main
\method run for reference.

\begin{table}[H]
\centering
\caption{High-pressure KV admission on DeskWork-Bench (fixed 240\,s switch and 1.8M KV tokens per worker for the pressure controls).}
\label{tab:headroom_pressure}
\begingroup\small
\setlength{\tabcolsep}{7pt}
\renewcommand{\arraystretch}{1.15}
\begin{tabular}{@{}lrrr@{}}
\toprule
Variant & Time (s) $\downarrow$ & P90 (s) $\downarrow$ & Hit (\%) $\uparrow$ \\
\midrule
\method & 1269.6 & 1037.8 & 95.12 \\
\midrule
Tight KV (control) & 1442.4 & 1112.0 & 93.63 \\
w/o KV budget & 2148.1 & 1822.9 & 68.53 \\
\bottomrule\end{tabular}\endgroup\end{table}

Removing the KV budget increases makespan by 48.9\%, raises P90
from 1,112.0 to 1,822.9\,s, and lowers the cache hit rate from
93.63\% to 68.53\%.

\begingroup
\setlength{\parskip}{0.25\baselineskip}
\clubpenalties 3 10000 10000 0\relax
\section{Detailed Related Work}
\label{app:detailed_related_work}

\paragraph{General RL training systems.}
RL training systems coordinate rollout generation and policy updates
across distributed resources. HybridFlow reshards actor-model parameters
between training and generation, RLinf plans distributed execution, and
AReaL overlaps generation with training while controlling data
staleness \citep{sheng2025hybridflow,yu2026rlinf,fu2025areal}.
LoRAM saves fine-tuning memory by training adapters on a pruned backbone
for use with the full model, and EDGC adapts gradient compression to entropy
\citep{zhang2025loram,yi2026edgc}. CHASe uses prediction changes across
epochs to select examples for annotation
\citep{zhang2025chase}. Synchronous policy updates wait for the entire
rollout batch to finish. \method decides which trajectories to admit
and which states to retain between model calls. We measure rollout
makespan using fixed-workload replay.

\paragraph{Long-tail rollout scheduling.}
Uneven generation lengths can create synchronization bubbles and make a
small number of responses determine an entire rollout step. RollPacker
uses tail batching to consolidate long-tail prompts into designated long
rounds, keeping the remaining rounds more balanced
\citep{gao2026rollpacker}. TailSieve uses partial-rollout completion status
as a training-free tail signal and jointly adapts tail routing and replica
allocation. It also evaluates MTP and DFlash in the resulting
low-concurrency tail pool \citep{xu2026tailsieve}. These approaches
address how long-tail work is organized across rounds or replicas.
Agentic rollout completion
also depends on tool delays and the state available when later model calls
resume. Because a few long-tail trajectories can dominate rollout
makespan, we additionally report P90 trajectory completion time in
Table~\ref{tab:main_results} to compare scheduling policies with less
sensitivity to stragglers.

\paragraph{Dynamic and agentic RL execution.}
Multi-turn workloads introduce dependencies among model execution,
environment interaction, and reward evaluation. Agentix studies serving
LLM agents as general programs \citep{luo2026agentix}. RollArt maps
agentic RL stages to heterogeneous hardware, decouples trajectory-level
generation, environment interaction, and reward computation, and overlaps
rollout with training through staleness-bounded weight synchronization
\citep{gao2026rollart}. DynaRL represents the RL pipeline as a dynamic
hypergraph and reallocates computation, memory, and communication
resources among components as bottlenecks change \citep{wang2026dynarl}.
Libra routes requests across heterogeneous tensor-parallel buckets using
tool-return signals and dynamically reallocates workers between rollout
and training through non-blocking elastic coordination
\citep{chen2026libra}.
Heddle targets agentic rollout stragglers through runtime prediction and
progressive trajectory prioritization, trajectory-aware placement and
migration, and adaptive model parallelism \citep{zhang2026heddle}.
WAR accelerates synchronous agentic rollouts through suffix speculation
under low load and cache-aware placement under high load
\citep{xu2026war}. These systems provide program-, trajectory-, pipeline-,
and cluster-level mechanisms for handling changing execution demands.
\method shifts scheduling emphasis from decode concurrency to cross-turn
state retention as contexts grow, with working sets bounded by both
KV-cache and recurrent-state capacities.

\paragraph{Cache-aware admission and state retention.}
State retained during tool execution consumes memory but can avoid
repeated prefill when a trajectory returns. CONCUR adjusts active-agent
admission using runtime cache signals to mitigate thrashing
\citep{chen2026concur}. ThunderAgent models execution, recomputation, and
idle caching costs to control program suspension, restoration, and
migration \citep{kang2026thunderagent}. Other systems manage interrupted
state directly: InferCept handles external-interaction interruptions
\citep{abhyankar2024infercept}, CachedAttention saves and preloads
multi-turn KV state through a memory and storage hierarchy
\citep{gao2024cachedattention}, and Continuum uses a KV-cache time-to-live
based on recovery cost and queueing delay \citep{li2025continuum}.
TokenCake combines opportunistic cache offloading during function calls
with graph-aware memory partitioning for multi-agent applications
\citep{bian2025tokencake}.
\citet{feng2026batchmakespan} size the KV-cache and recurrent-state
pools for the target workload and use trajectory-aware routing to promote
cross-turn reuse. Pacemaker jointly protects KV cache and recurrent state
to prioritize nearly complete sampling groups \citep{qu2026pacemaker}.
These designs establish the value of cache-aware execution across turns.
In embodied inference, VLA-Rolling reuses and refines unexecuted action
tails across control cycles \citep{he2026vlarolling}.
\method builds on this perspective by jointly controlling the competition
between decode batching and prefill recomputation for GPU service, and
between KV cache and recurrent state for device memory. Its one-way phase
transition changes the emphasis from concurrency to state reuse as the
batch progresses, while both memory capacities bound the protected
working set on hybrid backends.

\paragraph{Online serving and inference scheduling.}
Inference engines and routers supply the reuse and scheduling mechanisms
underlying these systems. SGLang's RadixAttention supports prefix reuse
across requests \citep{zheng2024sglang}. Preble balances prefix reuse and
load across replicas \citep{srivatsa2024preble}, while Sarathi-Serve uses
chunked prefill to limit interference with decode
\citep{agrawal2024sarathi}. Parrot exposes application-level dependencies
through semantic variables to coordinate related LLM calls
\citep{lin2024parrot}. At the parameter level, HMI shares weights
hierarchically across tenants, and FloE compresses and selectively
loads offloaded experts \citep{zhang2025hmi,zhou2025floe}. CHALICE jointly
optimizes weight codes and scales for FP4 hardware \citep{gu2026chalice}.
These mechanisms affect both the GPU service
cost of a model call and the cached state available at its destination.
\method uses backend timing and residency observations to guide
rollout-level decisions across model and tool turns. The phase comparison
therefore connects engine-level decode efficiency and prefix reuse to the
changing resource demands of the trajectory working set.

\paragraph{Speculative decoding.}
Speculative decoding amortizes target-model computation by verifying
multiple draft tokens in one pass. Draft \& Verify uses a layer-skipped
target model as the drafter. SWIFT adapts the skipped layers during
inference, and KNN-SSD uses nearest-neighbor search to match layer sets
to input domains \citep{zhang2024draftverify,xia2025swift,song2026knnssd}.
DFlash uses a target-conditioned diffusion model to draft a block in one
forward pass \citep{chen2026dflash}. DMTP uses native MTP for the first
token and DFlash for the rest, and SpecOPD trains parallel drafters by
distilling target predictions on independently sampled branches
\citep{shen2026dmtp,liu2026specopd}.
KVShot studies how giving the drafter access to the target KV cache can
improve acceptance at later steps \citep{liu2026kvshot}.
TALON shapes draft trees using token confidence, and Graft fills slots
opened by tree pruning with retrieved continuations
\citep{liu2026talon,shen2026graft}. D-Cut uses draft confidence to
allocate verification work across concurrent requests \citep{liu2026dcut}.
These methods change how tokens are proposed and verified within model
calls. \method schedules trajectories and retains reusable states across
calls. The main evaluation uses the same native MTP configuration for
all schedulers (\S\ref{sec:eval_setup}).

\paragraph{Multimodal inference.}
\citet{zhang2026lvlmsurvey} review how visual inputs affect encoding,
prefill, and decode costs in vision-language models. HybridKV and
Forcing-KV exploit differences across attention heads to compress
KV caches in multimodal language inference and autoregressive video
diffusion, respectively \citep{zeng2026hybridkv,ji2026forcingkv}.
OmniDelta allocates a retained-token budget across audio and video
and within each modality \citep{huang2026omnidelta}. In video-language
speculative decoding, SpecVLM prunes draft inputs using verifier
attention, and LVSpec relaxes verification for less visually relevant
tokens \citep{ji2025specvlm,ji2026lvspec}. These per-call costs can
accumulate over multi-turn workloads.

\endgroup
\end{document}